\documentclass[11pt]{article}
\usepackage[preprint]{acl}

\usepackage{times}
\usepackage{latexsym}
\usepackage[T1]{fontenc}
\usepackage[utf8]{inputenc}
\usepackage{microtype}
\usepackage{inconsolata}
\usepackage{amsmath,amssymb,mathtools}
\usepackage{booktabs}
\usepackage{arydshln}  
\usepackage{multirow}
\usepackage{graphicx}
\usepackage{xcolor}
\usepackage{enumitem}
\usepackage{url}
\usepackage{float}
\usepackage{afterpage}
\usepackage{capt-of}

\usepackage{array}
\usepackage{tikz}
\usetikzlibrary{arrows.meta,positioning,fit}

\newcommand{\ours}{\textsc{Ours}}

\definecolor{chartInk}{HTML}{202C38}
\definecolor{chartBlue}{HTML}{00659E}
\definecolor{chartRed}{HTML}{B64800}
\definecolor{chartRule}{HTML}{CDD5DE}
\newcommand{\ChartFont}{\fontfamily{phv}\fontsize{8}{9}\selectfont}
\newcommand{\ChartHead}{\fontfamily{phv}\bfseries\fontsize{8.5}{10}\selectfont}
\newcommand{\cexec}{\ensuremath{c_{\mathrm{exec}}}}
\newcommand{\sckpt}{\ensuremath{s_{\mathrm{ckpt}}}}

\title{Revisiting Execution and Persistence Granularity\\for Hybrid LLM Prefill}
\author{
  Pengyu Li\textsuperscript{1,2}\thanks{\,\,Corresponding author.} \quad
  Lei Tong\textsuperscript{1} \quad
  Hao Xiang\textsuperscript{1} \quad
  Chaoyu Guan\textsuperscript{1} \quad
  Hang Yao\textsuperscript{1} \\[2pt]
  \normalsize \textsuperscript{1}Tsingmao Intelligence Technology (Beijing) Co., Ltd. \quad
  \textsuperscript{2}Beihang University \\[2pt]
  \small \texttt{lipengyu2002@buaa.edu.cn}, \quad
  \texttt{\{tonglei, xianghao, frozenmad, mlguider\}@tsingmao.com}
}

\begin{document}
\maketitle

\begin{abstract}
Prefill--decode (PD) disaggregation eliminates interference between prefill and decode, improving the overall throughput of online serving systems. Meanwhile, executing prefill and decode on heterogeneous hardware to meet SLAs reduces inference cost. For prefill on PCIe-only GPU clusters, pipeline parallelism reduces communication to improve throughput compared with tensor parallelism, but introduces pipeline bubbles. Splitting long prompts into chunks can reduce these bubbles, but overly small chunks lead to queuing under heavy load. Therefore, the chunk size is critical yet difficult to choose under changing traffic. Existing dynamic chunking methods, such as SGLang, model dense self-attention cost and cannot adapt to open-source hybrid models with recurrent state and sparse attention. Moreover, inference engines often couple the execution chunk with recurrent-state checkpointing. Smaller chunks can therefore increase state-cache pressure, evict reusable prefixes, and amplify future recomputation.

To this end, we present a two-timescale scheduler that decouples execution granularity from state-persistence granularity. A fast load-aware controller selects the execution chunk, while a slower checkpoint-stride controller manages recurrent-state persistence. We implement our techniques within SGLang on an 8-GPU PCIe cluster serving both dense (Qwen2.5-14B) and MoE (GLM-5.3-Flash) models. Our method outperforms fixed chunk sizes and SGLang's dynamic chunking method.

\end{abstract}

\afterpage{
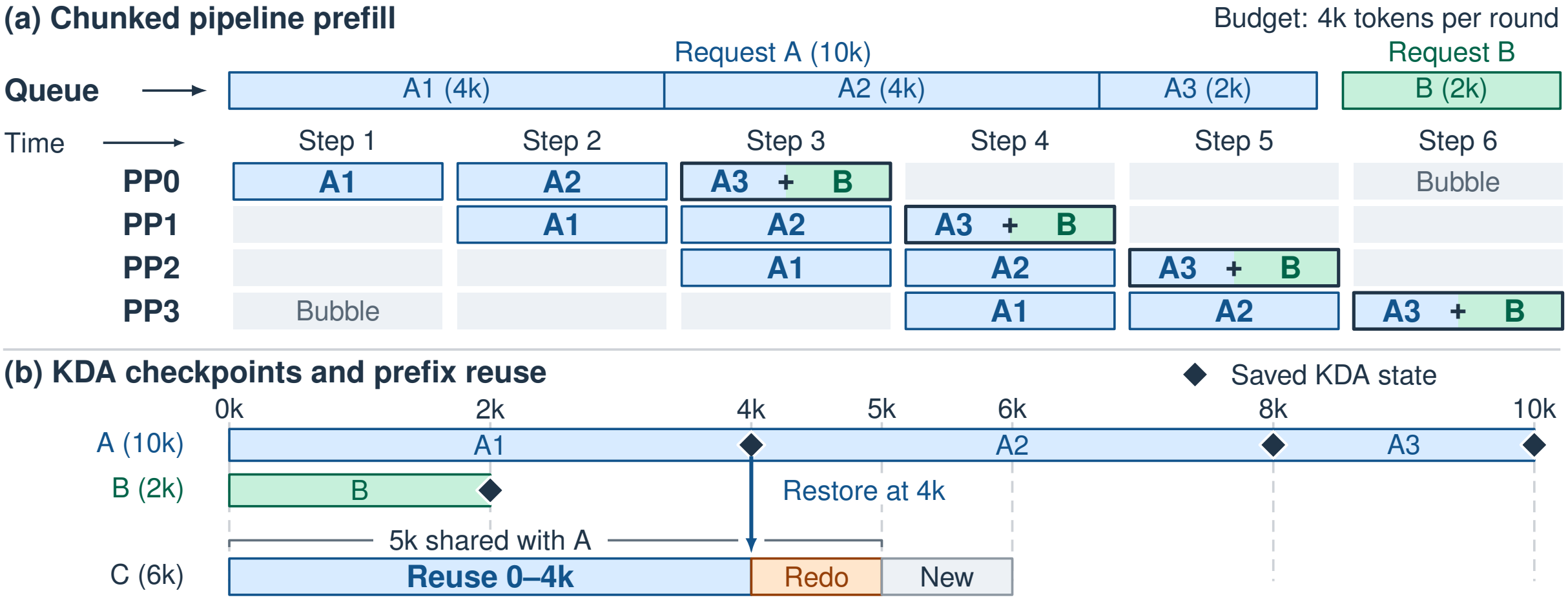
\begin{figure*}[t]
\centering
\definecolor{ppInk}{HTML}{203447}
\definecolor{ppA}{HTML}{12548C}
\definecolor{ppB}{HTML}{006449}
\definecolor{ppAFill}{HTML}{D8EBFF}
\definecolor{ppBFill}{HTML}{C6F0DB}
\definecolor{ppRedo}{HTML}{954009}
\definecolor{ppIdle}{HTML}{EDF1F5}
\resizebox{\linewidth}{!}{%
\begin{tikzpicture}[
 x=1.11111pt,y=.58pt,text=ppInk,line width=.6pt,line join=round,
 every node/.style={inner sep=0pt,font=\fontfamily{phv}\fontsize{7}{8}\selectfont},
 hd/.style={font=\fontfamily{phv}\bfseries\fontsize{7.8}{9}\selectfont},
 aa/.style={fill=ppAFill,draw=ppA},bb/.style={fill=ppBFill,draw=ppB},
 mark/.pic={\filldraw[draw=white,fill=ppInk,line width=.65pt]
   (0pt,3.5pt) -- (3.5pt,0pt) -- (0pt,-3.5pt) -- (-3.5pt,0pt) -- cycle;},
 pair/.pic={
   \fill[ppAFill] (-24,-8) rectangle (0,8);
   \fill[ppBFill] (0,-8) rectangle (24,8);
   \draw[ppInk,line width=.85pt] (-24,-8) rectangle (24,8);
   \node[text=ppA,hd] at (-13,0) {A3};
   \node[hd] at (0,0) {+};
   \node[text=ppB,hd] at (13,0) {B};}]
\node[anchor=west,hd] at (0,253) {(a) Chunked pipeline prefill};
\node[anchor=east] at (358,253) {Budget: 4k tokens per round};
\node[anchor=west,hd] at (0,222) {Queue};
\draw[ppInk,-{Latex[length=4pt]}] (32,222) -- (47,222);
\draw[aa] (52,214) rectangle (302,230);
\draw[ppA] (152,214) -- (152,230) (252,214) -- (252,230);
\draw[bb] (308,214) rectangle (358,230);
\node[text=ppA] at (177,238) {Request A (10k)};
\node[text=ppB] at (333,238) {Request B};
\foreach \x/\name in {102/A1 (4k),202/A2 (4k),277/A3 (2k)}
  \node[text=ppA] at (\x,222) {\name};
\node[text=ppB] at (333,222) {B (2k)};
\node[anchor=west] at (0,199) {Time};
\draw[ppInk,-{Latex[length=3pt]}] (23,199) -- (42,199);
\foreach \i in {1,...,6} \node at (51.5*\i+25.5,199) {Step \i};
\foreach \r in {0,...,3} {
 \begin{scope}[shift={(77,182-19*\r)}]
   \node[hd,anchor=east] at (-36,0) {PP\r};
   \foreach \j in {0,...,5} \fill[ppIdle] (51.5*\j-24,-8) rectangle ++(48,16);
   \begin{scope}[shift={(51.5*\r,0)}]
     \draw[aa] (-24,-8) rectangle (24,8); \node[text=ppA,hd] at (0,0) {A1};
     \draw[aa] (27.5,-8) rectangle (75.5,8); \node[text=ppA,hd] at (51.5,0) {A2};
     \pic at (103,0) {pair};
   \end{scope}
 \end{scope}
}
\node[text=ppInk!75] at (77,125) {Bubble};
\node[text=ppInk!75] at (334.5,182) {Bubble};
\draw[ppInk!22] (0,108) -- (358,108);
\node[hd,anchor=west] at (0,97) {(b) KDA checkpoints and prefix reuse};
\pic at (274,97) {mark}; \node[anchor=west] at (282,97) {Saved KDA state};
\foreach \n in {0,2,4,5,6,8,10} {
   \node at (52+30*\n,82) {\n k};
   \draw[ppInk!22,densely dashed] (52+30*\n,76) -- (52+30*\n,6);
}
\node[anchor=east,text=ppA] at (42,66) {A (10k)};
\node[anchor=east,text=ppB] at (42,46) {B (2k)};
\draw[aa] (52,59) rectangle (352,73);
\draw[ppA] (172,59) -- (172,73) (292,59) -- (292,73);
\foreach \x/\name in {112/A1,232/A2,322/A3} \node[text=ppA] at (\x,66) {\name};
\foreach \x in {172,292,352} \pic at (\x,66) {mark};
\draw[bb] (52,39) rectangle (112,53); \node[text=ppB] at (82,46) {B};
\pic at (112,46) {mark};
\draw[ppA,line width=1pt,-{Latex[length=4pt]}] (172,61) -- (172,18);
\node[anchor=west,text=ppA,fill=white,inner sep=1pt] at (178,46) {Restore at 4k};
\node[anchor=east] at (42,8) {C (6k)};
\draw[aa] (52,0) rectangle (172,16);
\draw[draw=ppRedo,fill=orange!20] (172,0) rectangle (202,16);
\draw[draw=ppInk!50,fill=ppIdle] (202,0) rectangle (232,16);
\node[text=ppA,hd] at (112,8) {Reuse 0--4k};
\node[text=ppRedo] at (187,8) {Redo}; \node at (217,8) {New};
\draw[ppInk!70] (52,21) -- (52,24) -- (169,24) (175,24) -- (202,24) -- (202,21);
\node[fill=white,inner xsep=4pt] at (112,24) {5k shared with A};
\end{tikzpicture}%
}
\caption{\textbf{Chunked pipeline prefill and KDA prefix caching.}}
\label{fig:chunked-pp-kda}
\end{figure*}
}
\section{Introduction}
\label{sec:introduction}

Large language models have demonstrated remarkable capabilities across a broad range of tasks~\citep{openai2023gpt4,qwen2025qwen3,hunyuan2026a13b}. However, serving them efficiently remains challenging in practice~\citep{yu2022orca}. Online workloads vary in concurrency, prompt length, and prefix reuse. Prefill and decode interfere with each other due to their distinct workload characteristics. Heterogeneous prefill--decode (PD) disaggregation separates them onto different nodes to improve throughput and reduce serving cost~\citep{zhong2024distserve,patel2024splitwise,hu2024tetriinfer,qin2025mooncake,jiang2025hexgen2}.

In our production deployment, as shown in Table~\ref{tab:prefill-parallelism}, we find that pipeline parallelism is a promising approach for running prefill on PCIe-only GPU clusters. Pipeline parallelism partitions the model across GPUs by layer and transfers only intermediate activations between neighboring stages, reducing communication relative to tensor-parallel alternatives~\citep{shoeybi2019megatron,narayanan2021megatron}. However, the sequential execution of pipeline stages introduces pipeline bubbles~\citep{huang2019gpipe,narayanan2019pipedream}. A common way to alleviate this problem is to divide the prefill workload into chunks and overlap their execution across stages~\citep{agrawal2024sarathi,hwang2026revisiting}.

\begin{table}[t]
\centering\small
\setlength{\tabcolsep}{2pt}
\begin{tabular*}{\columnwidth}{@{\extracolsep{\fill}}lrrr@{}}
\toprule
Metric & PP8 & TP2$\times$PP4 &
  \begin{tabular}[c]{@{}r@{}}TP$\times$CP 8\\interleave\end{tabular} \\
\midrule
Max. SLA TPM & \textbf{22M} & 19M & 8M \\
P50 TTFT (s) & 1.421 & 1.753 & 1.302 \\
\bottomrule
\end{tabular*}
\caption{Prefill parallelism for GLM-5.3-Flash (NVFP4) on eight Pro6000D GPUs at the max SLA-compliant rate (P50 $\le$ 1.8\,s, P90 $\le$ 4.8\,s, P99 $\le$ 10\,s).}
\label{tab:prefill-parallelism}
\end{table}

Small chunks reduce pipeline bubbles and suit lightly loaded, latency-sensitive workloads; large chunks process more tokens per step and improve throughput under heavy load. Online traffic changes over time, however, so a fixed chunk cannot adapt to all operating conditions, even when the system serves prefill alone.
This yields our first insight: \textbf{the preferred execution granularity is load-dependent, rather than fixed to a single value in online serving.}

Recent engines such as SGLang~\citep{zheng2024sglang} support dynamic chunking for pipeline-parallel prefill by fitting a quadratic latency model to profiled samples and solving for the chunk size whose incremental time matches a fixed target latency. However, this design has two limitations. First, the quadratic form assumes dense self-attention scaling, which mismatches hybrid models combining recurrent state (e.g., Kimi Delta Attention, KDA), sparse attention, and MoE~\citep{kimiteam2025kimilinear,glm5team2026glm5}. Second, the chunk size depends solely on the request's processed prefix length and ignores queue pressure, preventing adaptation to changing load.

Besides execution cost, current inference engines often couple the execution chunk with the recurrent-state checkpoint stride (Figure~\ref{fig:chunked-pp-kda}), forcing one parameter to control two granularities: when every execution boundary also creates a checkpoint, a small chunk that reduces pipeline bubbles also produces more recurrent-state checkpoints, introducing cache eviction and recomputation.

This leads to our second insight: \textbf{execution granularity and state-persistence granularity should be decoupled in hybrid LLM serving.} Execution chunks should track pipeline efficiency and queue pressure, whereas checkpoint strides should be governed independently by state-cache capacity, eviction, and prefix reuse.

Based on these two insights, we make the following contributions:
\begin{itemize}[leftmargin=*]
    \item \textbf{Decoupling insight.} We identify why load-agnostic dynamic chunking and coupled recurrent-state checkpointing fall short in chunked pipeline-parallel prefill for hybrid LLMs.
    \item \textbf{Two-timescale scheduler.} We design an online scheduler that separates these decisions across timescales: a fast execution controller selects chunks per step from pending uncached work and profiled pipeline cost, while a slow persistence controller adapts checkpoint stride from state-pool telemetry and observed reuse.
    \item \textbf{Implementation and evaluation.} We implement our scheduler on an eight-GPU PCIe Pro6000D cluster and evaluate it on both hybrid (GLM-5.3-Flash) and dense (Qwen2.5-14B) LLMs, reducing geometric-mean P50 TTFT by $1.44$--$2.89\times$ over fixed chunks, $2.48\times$ over SGLang dynamic chunking, and $4.4$--$38.6\times$ under eviction stress.
\end{itemize}

\section{Background and Motivation}
\label{sec:background}

\afterpage{%
\begin{figure}[t]
\centering
\begin{tikzpicture}[x=1pt,y=0.64pt,every node/.style={inner sep=0pt,font=\ChartFont},text=chartInk]
\path[use as bounding box] (0,-3) rectangle (218,320);

\begin{scope}[yshift=6pt]
\node[anchor=west,font=\ChartHead] at (0,300) {Chunk size};
\draw[chartBlue,line width=1pt] (84,300) -- (98,300);
\fill[chartBlue] (91,300) circle (2.1pt);
\node[anchor=west] at (101,300) {1,024};
\draw[chartRed,line width=1pt,dash pattern=on 3pt off 2pt] (139,300) -- (153,300);
\draw[chartRed,fill=white,line width=.9pt] ([xshift=-2.2pt,yshift=-2.2pt]146,300) rectangle ++(4.4pt,4.4pt);
\node[anchor=west] at (156,300) {4,096};

\node[anchor=west,font=\ChartHead] at (0,286) {(a) Warm traffic, 89.8\% hit rate};

\foreach \v/\y in {1/200.8, 2/219.6, 5/244.4, 10/263.2}{
  \draw[chartRule] (40,\y) -- (205,\y);
  \node[anchor=east,text=chartInk!75] at (36,\y) {\v};}
\node[anchor=east,text=chartInk!75] at (36,182) {0.5};

\draw[chartInk,dash pattern=on 2pt off 2pt,line width=.7pt] (40,216.7) -- (205,216.7);
\node[anchor=south west,fill=white,inner xsep=2pt,text=chartInk] at ([yshift=1.5pt]43,216.7) {1.8 s};

\draw[chartInk,line width=.7pt] (40,182) -- (205,182);
\draw[chartInk,line width=.7pt] (40,182) -- (40,275);

\draw[chartRed,line width=1pt,dash pattern=on 3pt off 2pt]
  (47.2,202.9) -- (83.0,202.7) -- (126.1,209.4) -- (147.6,208.3)
  -- (169.1,210.1) -- (183.5,209.2) -- (197.8,231.2);
\foreach \x/\y in {47.2/202.9, 83.0/202.7, 126.1/209.4, 147.6/208.3, 169.1/210.1, 183.5/209.2, 197.8/231.2}
  {\draw[chartRed,fill=white,line width=.9pt] ([xshift=-2.2pt,yshift=-2.2pt]\x,\y) rectangle ++(4.4pt,4.4pt);}

\draw[chartBlue,line width=1pt]
  (47.2,191.5) -- (83.0,192.3) -- (126.1,196.0) -- (140.4,196.3)
  -- (154.8,230.2) -- (169.1,265.4);
\foreach \x/\y in {47.2/191.5, 83.0/192.3, 126.1/196.0, 140.4/196.3, 154.8/230.2, 169.1/265.4}
  {\fill[chartBlue] (\x,\y) circle (2.1pt);}

\node[anchor=east,text=chartBlue] at (162,272) {10.8 s};
\draw[chartBlue,line width=.6pt,-{Stealth[length=3pt]}] (163,270) -- (167.5,266.5);

\foreach \t/\x in {1/47.2, 6/83.0, 12/126.1, 18/169.1, 22/197.8}{
  \draw[chartInk] (\x,182) -- ([yshift=-3pt]\x,182);
  \node[anchor=north,text=chartInk!75] at ([yshift=-4.5pt]\x,182) {\t};}
\node[anchor=north,font=\ChartHead] at ([yshift=-13.5pt]122,182) {Offered input rate (M tokens/min)};
\node[anchor=south,rotate=90,font=\ChartHead] at (12,228) {P50 TTFT (s)};
\end{scope}

\node[anchor=west,font=\ChartHead] at (0,142) {(b) Cold traffic, 0\% hit rate};

\foreach \v/\y in {2/48.8, 5/73.6, 10/92.4, 30/125.0}{
  \draw[chartRule] (40,\y) -- (205,\y);
  \node[anchor=east,text=chartInk!75] at (36,\y) {\v};}
\node[anchor=east,text=chartInk!75] at (36,30) {1};

\draw[chartInk,dash pattern=on 2pt off 2pt,line width=.7pt] (40,45.4) -- (205,45.4);
\node[anchor=south west,fill=white,inner xsep=2pt,text=chartInk] at ([yshift=1.5pt]43,45.4) {1.8 s};

\draw[chartInk,line width=.7pt] (40,30) -- (205,30);
\draw[chartInk,line width=.7pt] (40,30) -- (40,130);

\draw[chartRed,line width=1pt,dash pattern=on 3pt off 2pt]
  (55,38.4) -- (105,47.5) -- (155,47.1) -- (205,88.4);
\foreach \x/\y in {55/38.4, 105/47.5, 155/47.1, 205/88.4}
  {\draw[chartRed,fill=white,line width=.9pt] ([xshift=-2.2pt,yshift=-2.2pt]\x,\y) rectangle ++(4.4pt,4.4pt);}

\draw[chartBlue,line width=1pt]
  (55,35.6) -- (105,39.1) -- (155,101.3) -- (205,124.9);
\foreach \x/\y in {55/35.6, 105/39.1, 155/101.3, 205/124.9}
  {\fill[chartBlue] (\x,\y) circle (2.1pt);}

\node[anchor=east,text=chartBlue] at (152,112) {14.8 s};
\node[anchor=south east,text=chartBlue] at (203,127) {33.4 s};
\node[anchor=north west,text=chartRed] at (196,81) {7.6 s};

\foreach \t/\x in {1.0/55, 1.5/105, 2.0/155, 2.5/205}{
  \draw[chartInk] (\x,30) -- ([yshift=-3pt]\x,30);
  \node[anchor=north,text=chartInk!75] at ([yshift=-4.5pt]\x,30) {\t};}
\node[anchor=north,font=\ChartHead] at ([yshift=-13.5pt]122,30) {Offered input rate (M tokens/min)};

\node[anchor=south,rotate=90,font=\ChartHead] at (12,80) {P50 TTFT (s)};

\end{tikzpicture}\par
\par
\caption{Homogeneous warm (90k shared + 10k unique) and cold (32k uncached) traffic ramps.}
\label{fig:ramp-crossover}
\end{figure}
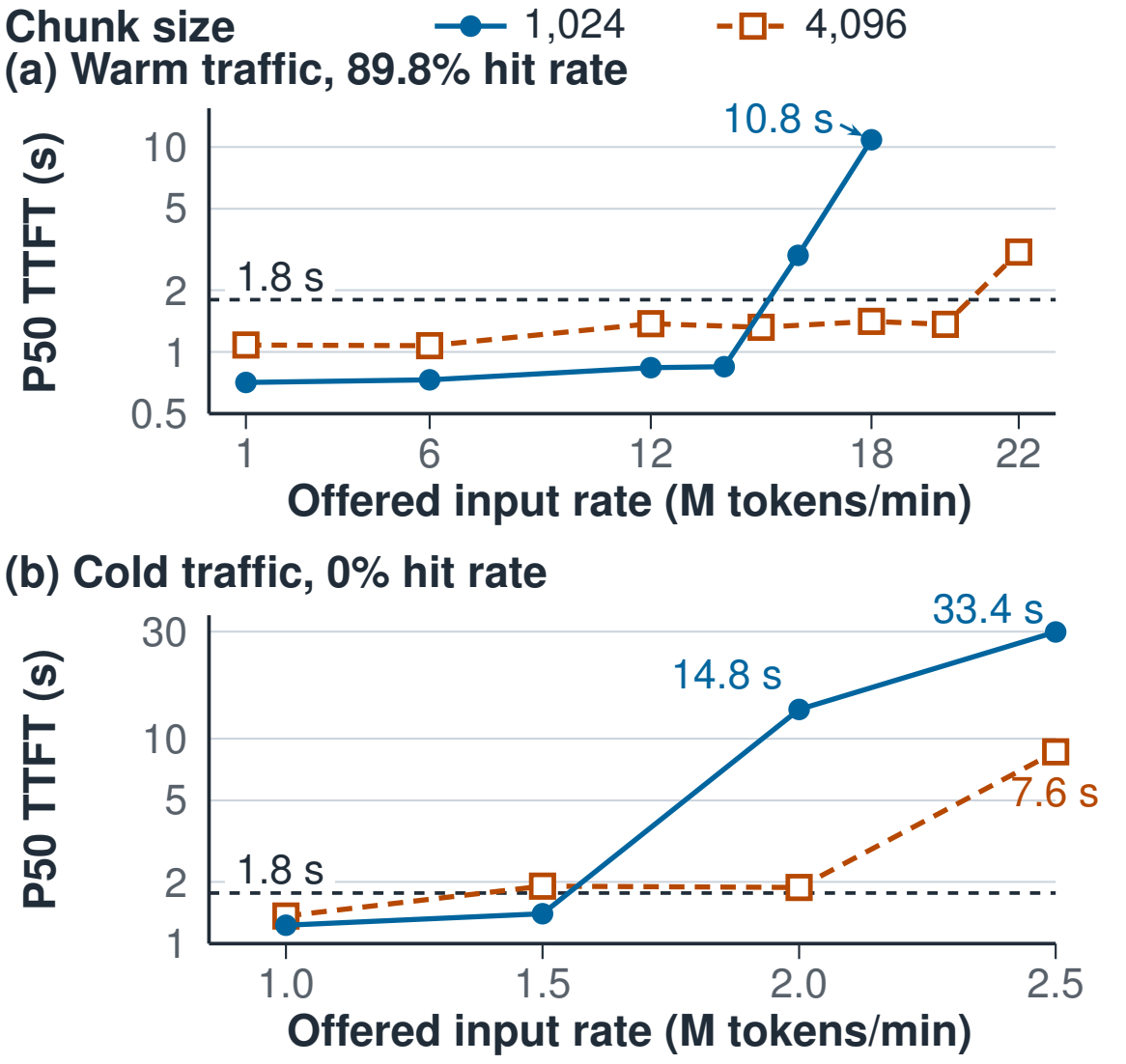
}

\subsection{KDA Prefix Caching in Chunked Pipeline Prefill}
\label{sec:kda-prefix-cache}

Chunked pipeline parallelism assigns consecutive layers to different GPUs and lets chunks (microbatches) flow through each stage to reduce pipeline bubbles. In Figure~\ref{fig:chunked-pp-kda}a, request A (10k tokens) is split into 4k, 4k, and 2k chunks. Request B (2k tokens) joins A's last chunk with independent states. With $P$ stages and bottleneck stage time $T(c)$ for a $c$-token chunk, draining $n$ pending tokens takes
$L(n,c)=(\lceil n/c\rceil+P-1)\,T(c)$, where $(P-1)\,T(c)$ is the bubble. Small chunks shrink the bubble but lower throughput $\mu(c)=c/T(c)$.

By convention, the execution chunk size also sets recurrent-state checkpoint granularity: checkpoints are saved at chunk boundaries and at each request's final token (Figure~\ref{fig:chunked-pp-kda}b). A request resumes only from a saved state, so request C, sharing 5k tokens with A, restarts from A's 4k checkpoint and recomputes the remaining 1k.

\begin{table}[t]
\centering
\footnotesize
\setlength{\tabcolsep}{1.5pt}
\begin{tabular*}{\columnwidth}{@{\extracolsep{\fill}}rlrrrr@{}}
\toprule
Chunk & Stride
& \begin{tabular}[c]{@{}r@{}}Hit\\rate\end{tabular}
& \begin{tabular}[c]{@{}r@{}}Load-back\\tokens\end{tabular}
& \begin{tabular}[c]{@{}r@{}}Recompute\\tokens\end{tabular}
& \begin{tabular}[c]{@{}r@{}}P50\\TTFT (s)\end{tabular} \\
\midrule
1,024 & Coupled & 10.6\% & 0.52M & 4.42M & 40.24 \\
       & 4,096   & 77.1\% & 3.81M & 1.13M & \textbf{0.54} \\
       & \textit{HBM ref.}$^\dagger$ & \textit{80.5\%} & \textit{3.98M}$^\dagger$ & \textit{0.97M} & \textit{0.45} \\
\midrule
2,048 & Coupled & 29.7\% & 1.47M & 3.48M & 15.25 \\
       & 4,096   & 77.6\% & 3.84M & 1.11M & \textbf{0.62} \\
       & \textit{HBM ref.}$^\dagger$ & \textit{80.5\%} & \textit{3.98M}$^\dagger$ & \textit{0.97M} & \textit{0.54} \\
\bottomrule
\end{tabular*}
\caption{Checkpoint policies under host-DRAM offload (4.94M tokens, 1.0 RPS). $^\dagger$HBM-resident reference.}
\label{tab:checkpoint-decoupling}
\end{table}

\subsection{Why Use Dynamic Chunking and Decoupled Checkpointing?}
\label{sec:motivation-observation}

Two observations motivate our design. First, as shown in Figure~\ref{fig:ramp-crossover}, a 1,024-token chunk produces lower TTFT under lower TPM. However, its TTFT rises significantly under higher TPM compared with a 4,096-token chunk. Therefore, a fixed chunk size cannot be best across varying loads.

Second, we find that checkpoint persistence is another key factor that affects TTFT. We evaluate our production trace under load exceeding HBM KV and recurrent-state capacity, where cached states offload to host memory. Under coupled checkpointing, small execution chunks create dense checkpoints that exhaust the host state pool and trigger eviction-induced recomputation. By fixing the execution chunk size and increasing persistence granularity to a 4,096-token stride, prefix-cache hit rate rises from 10.6\% to 77.1\% at a 1,024-token chunk (reducing P50 TTFT from 40.24\,s to 0.54\,s, a $74\times$ speedup) and from 29.7\% to 77.6\% at a 2,048-token chunk (15.25\,s to 0.62\,s, $25\times$ speedup), as shown in Table~\ref{tab:checkpoint-decoupling}. Crucially, this speedup stems from eliminating eviction-induced recomputation rather than from host-DRAM load-back overhead: decoupling increases cached load-back volume by $2.6\times$--$7.3\times$ (0.52M$\to$3.81M at $c=1{,}024$ and 1.47M$\to$3.84M at $c=2{,}048$) yet finishes in 0.54--0.62\,s---within $0.09$\,s of the HBM-resident reference without host offload---whereas coupled checkpointing forces 4.42M and 3.48M recomputed tokens that saturate the prefill queue.

\section{Decoupled Execution and State Persistence}
\label{sec:method}

\subsection{Design Overview}
\label{sec:design-overview}

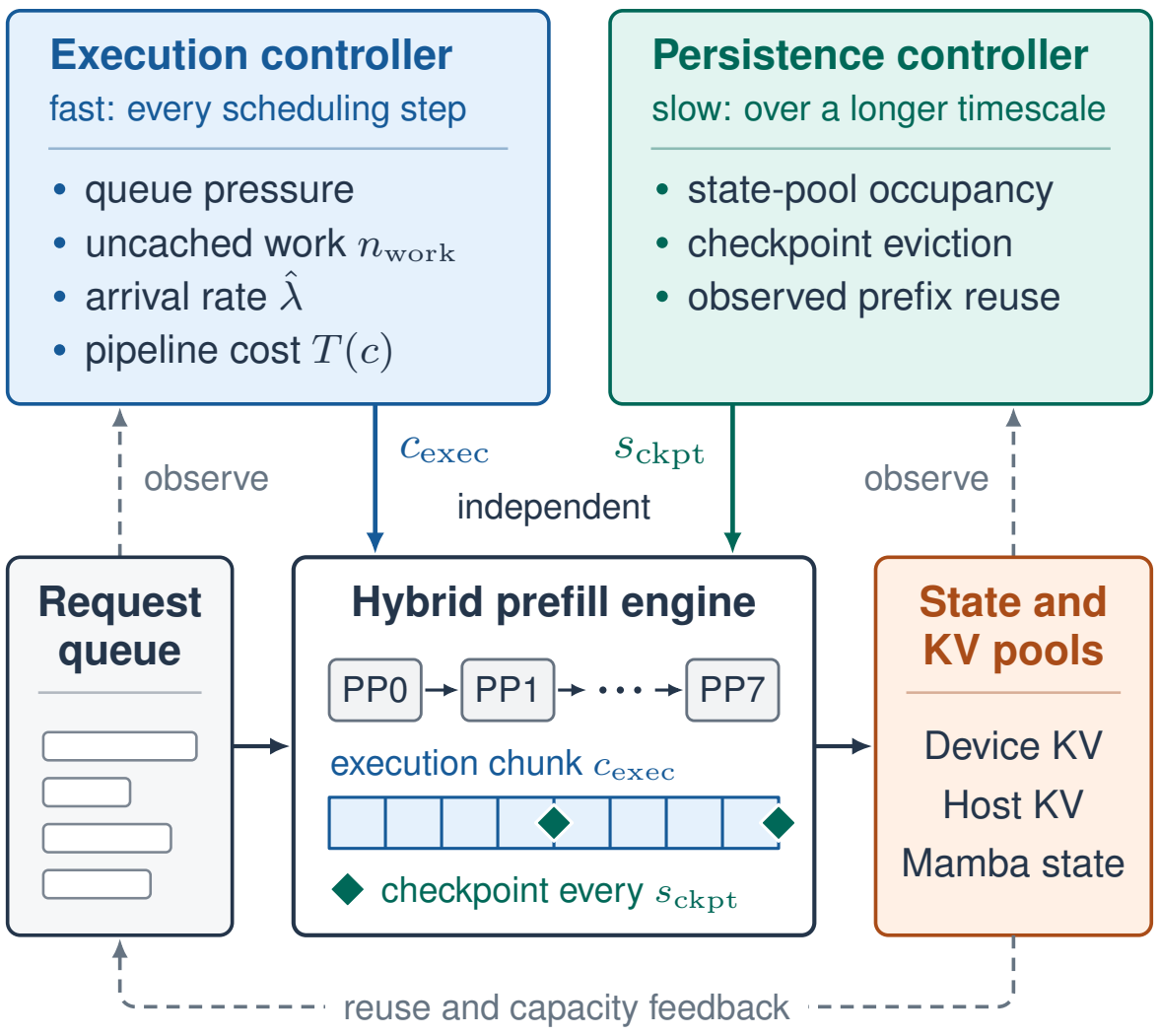
\begin{figure}[t]
\centering
\definecolor{ovInk}{HTML}{24354A}
\definecolor{ovBlue}{HTML}{165A98}
\definecolor{ovBlueFill}{HTML}{E5F1FC}
\definecolor{ovTeal}{HTML}{006858}
\definecolor{ovTealFill}{HTML}{E2F4F0}
\definecolor{ovOrange}{HTML}{A94C18}
\definecolor{ovOrangeFill}{HTML}{FFF0E5}
\definecolor{ovGray}{HTML}{667482}
\resizebox{\linewidth}{!}{%
\begin{tikzpicture}[
  x=1pt,y=1pt,line join=round,text=ovInk,
  every node/.style={inner sep=0pt,anchor=base,
    font=\fontfamily{phv}\fontsize{7.6}{9}\selectfont},
  hd/.style={font=\fontfamily{phv}\bfseries\fontsize{8.2}{9.5}\selectfont},
  sm/.style={font=\fontfamily{phv}\fontsize{6.9}{8}\selectfont},
  panel/.style={rounded corners=2.5pt,line width=.7pt},
  decide/.style={line width=.9pt,shorten >=.6pt,
    -{Latex[length=4.2pt,width=3.6pt]}},
  data/.style={draw=ovInk,line width=.8pt,shorten >=.6pt,
    -{Latex[length=4pt,width=3.4pt]}},
  observe/.style={draw=ovGray,line width=.7pt,shorten >=.6pt,
    dash pattern=on 2.6pt off 1.8pt,-{Latex[length=3.8pt,width=3.2pt]}},
  ckpt/.pic={\filldraw[draw=white,fill=ovTeal,line width=.6pt]
    (0,3.6) -- (3.6,0) -- (0,-3.6) -- (-3.6,0) -- cycle;}]

\draw[panel,draw=ovBlue,fill=ovBlueFill] (0,124) rectangle (106,201);
\node[hd,text=ovBlue,anchor=base west] at (8,189.5) {Execution controller};
\node[sm,text=ovBlue,anchor=base west] at (8,179.5) {fast: every scheduling step};
\draw[ovBlue!45,line width=.5pt] (8,174) -- (98,174);
\foreach \y/\t in {163.5/{queue pressure},
                   153/{uncached work $n_{\mathrm{work}}$},
                   142.5/{arrival rate $\hat{\lambda}$},
                   132/{pipeline cost $T(c)$}}{
  \fill[ovBlue] (10.2,\y+2.6) circle (1.1);
  \node[anchor=base west] at (15,\y) {\t};}

\draw[panel,draw=ovTeal,fill=ovTealFill] (118,124) rectangle (224,201);
\node[hd,text=ovTeal,anchor=base west] at (126,189.5) {Persistence controller};
\node[sm,text=ovTeal,anchor=base west] at (126,179.5) {slow: over a longer timescale};
\draw[ovTeal!45,line width=.5pt] (126,174) -- (216,174);
\foreach \y/\t in {163.5/{state-pool occupancy},
                   153/{checkpoint eviction},
                   142.5/{observed prefix reuse}}{
  \fill[ovTeal] (128.2,\y+2.6) circle (1.1);
  \node[anchor=base west] at (133,\y) {\t};}

\draw[observe] (22,94) -- (22,124);
\draw[decide,draw=ovBlue] (72,124) -- (72,94);
\draw[decide,draw=ovTeal] (142,124) -- (142,94);
\draw[observe] (197,94) -- (197,124);
\node[sm,text=ovGray,anchor=base west] at (26.5,107.2) {observe};
\node[sm,text=ovGray,anchor=base east] at (192.5,107.2) {observe};
\node[text=ovBlue,anchor=base west,font=\fontsize{8.6}{10}\selectfont]
  at (76.5,113.5) {$\cexec$};
\node[text=ovTeal,anchor=base east,font=\fontsize{8.6}{10}\selectfont]
  at (137.5,113.5) {$\sckpt$};
\node[sm] at (107,101.5) {independent};

\draw[panel,draw=ovInk,fill=ovInk!4] (0,20) rectangle (44,94);
\node[hd] at (22,82.5) {Request};
\node[hd] at (22,73) {queue};
\draw[ovInk!35,line width=.5pt] (6,67.5) -- (38,67.5);
\foreach \y/\w in {57/30,48/17,39/25,30/21}
  \draw[draw=ovInk!60,fill=white,line width=.5pt,rounded corners=1pt]
    (7,\y-2.75) rectangle (7+\w,\y+2.75);

\draw[panel,draw=ovInk,fill=white,line width=.8pt] (56,20) rectangle (158,94);
\node[hd] at (107,82.5) {Hybrid prefill engine};
\foreach \x/\t in {72/PP0,98/PP1,142/PP7}{
  \draw[draw=ovInk!70,fill=ovInk!6,line width=.55pt,rounded corners=1.5pt]
    (\x-9,62) rectangle (\x+9,74);
  \node[sm] at (\x,65.6) {\t};}
\foreach \x in {116.6,120,123.4} \fill[ovInk] (\x,68) circle (.7);
\foreach \a/\b in {81/89,107/114,126/133}
  \draw[draw=ovInk,line width=.6pt,-{Latex[length=3pt,width=2.6pt]}]
    (\a+.8,68) -- (\b-.6,68);
\node[sm,text=ovBlue,anchor=base west] at (63,51.5) {execution chunk $\cexec$};
\draw[draw=ovBlue,fill=ovBlueFill,line width=.6pt] (63,37) rectangle (151,47);
\foreach \x in {74,85,...,140} \draw[ovBlue,line width=.6pt] (\x,37) -- (\x,47);
\pic at (107,42) {ckpt};
\pic at (151,42) {ckpt};
\pic at (66.6,29) {ckpt};
\node[sm,text=ovTeal,anchor=base west] at (73,26.5) {checkpoint every $\sckpt$};

\draw[panel,draw=ovOrange,fill=ovOrangeFill] (170,20) rectangle (224,94);
\node[hd,text=ovOrange] at (197,82.5) {State and};
\node[hd,text=ovOrange] at (197,73) {KV pools};
\draw[ovOrange!45,line width=.5pt] (176,67.5) -- (218,67.5);
\foreach \y/\t in {54.5/Device KV,43/Host KV,31.5/Mamba state}
  \node at (197,\y) {\t};

\draw[data] (44,57) -- (56,57);
\draw[data] (158,57) -- (170,57);

\draw[observe,rounded corners=3pt] (197,20) -- (197,6) -- (22,6) -- (22,20);
\node[sm,text=ovGray,fill=white,inner xsep=3.5pt,inner ysep=1.5pt]
  at (109.5,3.6) {reuse and capacity feedback};
\end{tikzpicture}%
}
\caption{\textbf{Design overview.}}
\label{fig:design-overview}
\end{figure}

Figure~\ref{fig:design-overview} summarizes our two-timescale scheduler, which
decouples execution granularity from state-persistence granularity through two
independent controllers.  At every scheduling step, the \emph{fast execution
controller} (Section~\ref{sec:execution-controller}) chooses the execution
chunk $\cexec$ from queue pressure, pending uncached work, arrival rate, and
profiled pipeline cost.  Over longer decision windows, the \emph{slow
persistence controller} (Section~\ref{sec:slow-controller}) independently sets
the recurrent-state checkpoint stride $\sckpt$ from state-pool occupancy,
eviction telemetry, and observed prefix reuse.

%

\subsection{Fast Execution Controller}
\label{sec:execution-controller}

At each scheduling step, the fast controller selects an execution chunk $\cexec$ for the next prefill step. Small chunks reduce the pipeline bubble and improve responsiveness when little work is queued.

At startup, the controller profiles every candidate chunk on all pipeline stages to obtain the bottleneck latency $T(c)$ and throughput $\mu(c)$ of Section~\ref{sec:kda-prefix-cache}. We retain only the strict throughput Pareto frontier, yielding a discrete candidate set $\mathcal{C}$ that reflects the deployed model and hardware instead of an assumed dense-transformer cost model.

At runtime, the controller estimates the work that must actually be computed. The
uncached portion of each waiting request---accounting for alignment recomputation
under the active checkpoint stride---together with the unfinished work of
the request in flight forms the pending work $n_{\mathrm{work}}$, and its recent
rate forms the uncached arrival rate $\hat{\lambda}$.

The controller then discards candidates whose throughput cannot sustain the observed arrival rate, keeping $\mathcal{C}_{\mathrm{feas}}=\{c\in\mathcal{C}:\hat{\lambda}\le\rho_{\max}\mu(c)\}$, and among these minimizes a queueing-penalized drain objective,
\begin{equation}
\label{eq:fast-objective}
\cexec^{*}=\arg\min_{c\in\mathcal{C}_{\mathrm{feas}}}
\frac{(\lceil n_{\mathrm{work}}/c\rceil+P-1)\,T(c)}
     {1-\hat{\lambda}/\mu(c)}.
\end{equation}
The numerator is the drain time $L(n_{\mathrm{work}},c)$ of Section~\ref{sec:kda-prefix-cache}, including fill and drain. The denominator penalizes candidates operating close to their sustainable throughput, where queueing would otherwise grow. If no candidate is feasible, the controller selects the largest candidate to drain the queue promptly.

Upshifts apply immediately, because an undersized chunk amplifies queue growth.
Downshifts require a sustained cost advantage over a pipeline-calibrated hold
period and commit only at a safe chunk boundary, although that advantage
accumulates even while a request is still being processed. The selected chunk
governs only the current prefill step; checkpoint persistence is chosen
independently by the slow controller in Section~\ref{sec:slow-controller}.

\begin{figure*}[t]
\centering
\includegraphics[width=\textwidth]{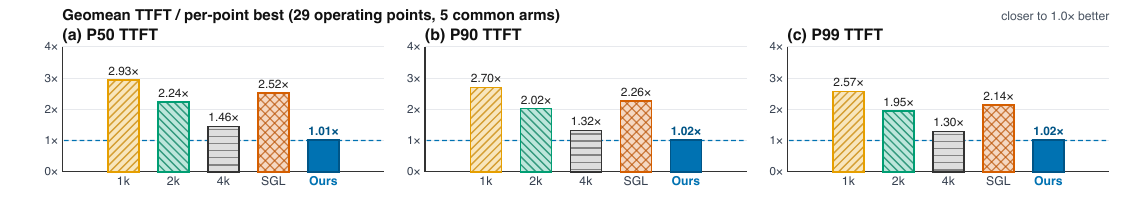}
\caption{Geometric-mean TTFT normalized to the per-point best across all 29 operating points.}
\label{fig:geomean-ratio}
\end{figure*}

\begin{figure*}[t]
\centering
\includegraphics[width=\textwidth]{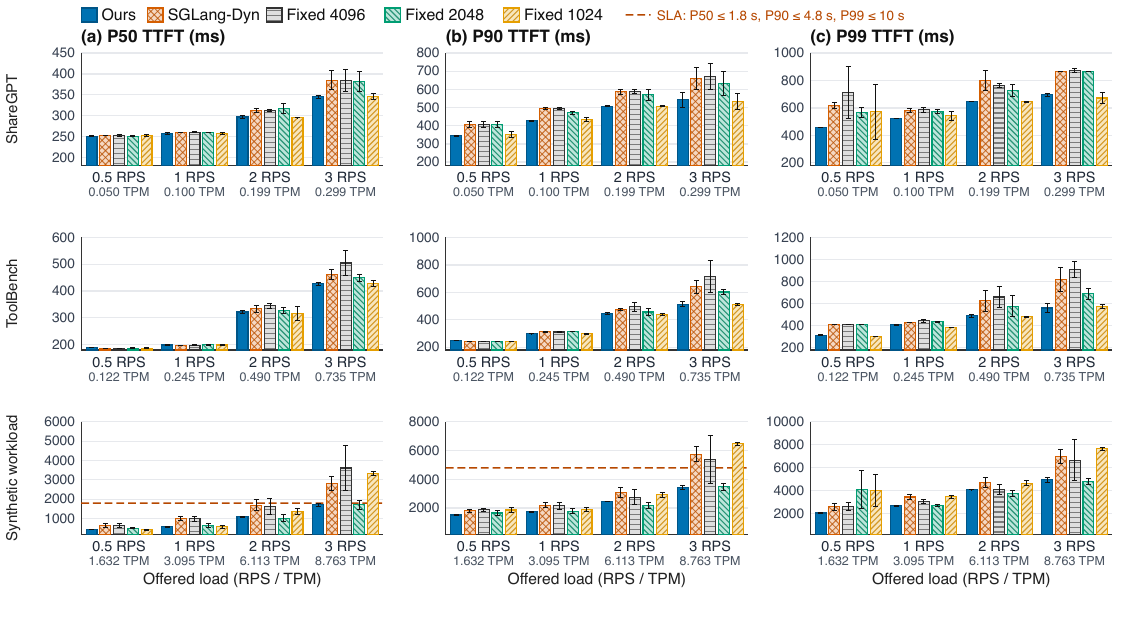}
\caption{Low-memory-pressure TTFT on ShareGPT, ToolBench, and synthetic \texttt{std\_mixed}.}
\label{fig:lowpressure-main}
\end{figure*}

\subsection{Slow Persistence Controller}
\label{sec:slow-controller}

The slow controller updates the checkpoint stride over longer decision windows
using rank-wise state-pool telemetry.  It selects from a small discrete set of
coarse strides and applies each decision only to newly admitted requests
(per-request stride pinning), never rewriting in-flight state layouts.
Following the same feasibility-first structure as the fast controller, it
separates proactive capacity protection from soft reuse optimization.

Let $\mathcal{D}$ denote the active document working set and
$C_{\mathrm{state}}$ the available recurrent-state capacity.  The controller
approximates the steady-state occupancy of a candidate stride $s$ with the
conservative heuristic
\begin{equation}
\widehat{o}(s)=
\frac{\sum_{d\in\mathcal{D}}\lceil |d|/s\rceil}
     {C_{\mathrm{state}}},
\label{eq:state-occupancy}
\end{equation}
and defines the feasible set $\mathcal{S}_{\mathrm{safe}}=\{s:\widehat{o}(s)\le\rho_{\mathrm{safe}}\}$ under target headroom $\rho_{\mathrm{safe}}$.
Because stride changes apply only to newly admitted requests, Eq.~\ref{eq:state-occupancy}
is a steady-state projection rather than a strict physical bound: during
transitions, older fine-grained checkpoints, final-token states, and branching
prefixes remain co-resident until evicted.  To cover this transient mixed-stride
lag under streaming traffic, an observed-pressure guard floors $\widehat{o}(s)$
from measured physical pool occupancy whenever sustained evictions or
multi-stride eviction holes appear.  When the current stride leaves
$\mathcal{S}_{\mathrm{safe}}$, this proactive capacity guard immediately
commits the smallest feasible coarser candidate (or steps coarser if none is
feasible) without waiting for cost confirmation, mitigating state-pool
thrashing and the resulting prefix recomputation.

When the current stride is feasible, the controller treats prefix-reuse
alignment as a soft optimization.  Since a request resumes only from a saved
checkpoint, tokens between its last reusable recurrent state and its KV prefix
match must be recomputed.  Let $R(s)$ be this expected alignment residual under
stride $s$, weighted by the forecast reuse rate and normalized by the window's
uncached work.  Within $\mathcal{S}_{\mathrm{safe}}$, the controller balances
reuse alignment against state-pool headroom by minimizing
\begin{equation}
\label{eq:slow-objective}
s^{*}=\arg\min_{s\in\mathcal{S}_{\mathrm{safe}}}
R(s)+\omega_{\mathrm{state}}\frac{\widehat{o}(s)}{\rho_{\mathrm{safe}}},
\end{equation}
where $\omega_{\mathrm{state}}$ weights occupancy relative to recomputation.
Cost-driven switches require sufficient reuse evidence, no active eviction
churn, a predicted gain above $g_{\min}$, and consecutive confirming windows,
followed by a cooldown to prevent oscillation.  Closed-form estimators for $\mathcal{D}$ and $R(s)$ and full
parameters are given in Appendix~\ref{app:implementation}.

\section{Evaluation}
\label{sec:evaluation}

\subsection{Experimental Setup}
\label{sec:experimental-setup}

\begin{figure*}[t]
\centering
\includegraphics[width=\textwidth]{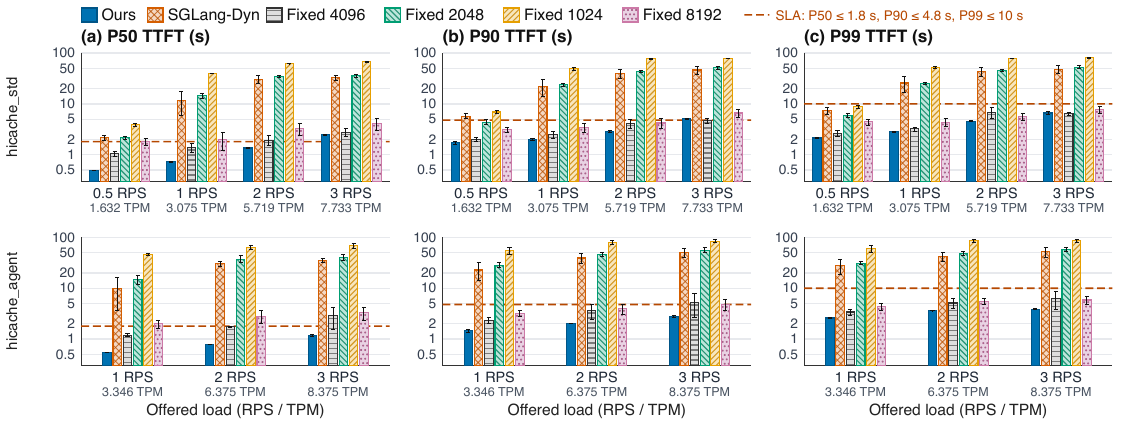}
\caption{Eviction-stress TTFT on replayed production traces (log scale).}
\label{fig:table3-evict}
\end{figure*}

\begin{figure*}[t]
\centering
\includegraphics[width=\textwidth]{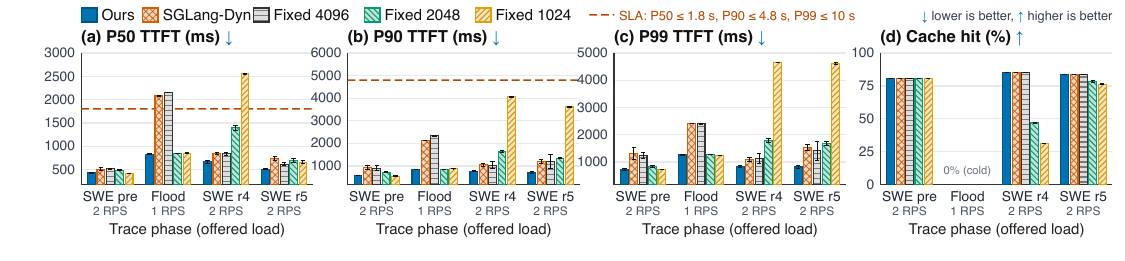}
\caption{Mixed SWE-agent and LongBench flood stress trace across four phases.}
\label{fig:mixed-flood}
\end{figure*}

We evaluate the hybrid GLM-5.3-Flash-NVFP4 model (320B total, 18B
active)~\citep{glm5team2026glm5} and the dense Qwen2.5-14B-Instruct-AWQ model
on eight PCIe-only Pro6000D GPUs, against SGLang dynamic chunking and fixed
chunk sizes.  Traffic comes from synthetic mixtures derived from our production trace
(\texttt{std\_mixed}, \texttt{agent\_burst}, and \texttt{rag\_heavy}), public
multi-turn workloads (ShareGPT~\citep{sharegpt2023} and
ToolBench~\citep{qin2024toolllm}), and a mixed stress trace combining
SWE-agent~\citep{yang2024sweagent} trajectories with
LongBench~\citep{bai2024longbench} documents.
\texttt{std\_mixed} mixes deep-, shallow-, and partial-prefix hits with cold
requests.  \texttt{agent\_burst} adds bursty arrivals, and \texttt{rag\_heavy}
emphasizes long cold contexts.  We report P50/P90/P99 TTFT (ms unless noted)
and cache hit rate at an offered load given in TPM (M input tokens/min) and
RPS (requests/s).  Bars report the mean over three runs with $\pm$ standard deviation.

\subsection{End-to-End TTFT}
\label{sec:preliminary-results}

Figure~\ref{fig:geomean-ratio} aggregates all 29 operating points (17
production-trace, 8 ShareGPT/ToolBench, and 4 mixed-trace phases), normalized
to the per-point best among the five methods.  In geometric mean, \ours{} stays
within $1.02\times$ of the per-point best ($1.01\times$ at P50; $1.02\times$ at
P90/P99), versus $2.93\times$, $2.24\times$, $1.46\times$, and $2.52\times$ for
Fixed 1024, Fixed 2048, Fixed 4096, and SGLang-Dyn at P50 ($2.57\times$,
$1.95\times$, $1.30\times$, and $2.14\times$ at P99).

\paragraph{Public workloads.}
Figure~\ref{fig:lowpressure-main} (top) reports ShareGPT under light memory
pressure.  All configurations perform similarly at light load; as the rate
grows, \ours{} and Fixed 1024 pull ahead, with \ours{} achieving the lowest
P50 at 0.5 and 3.0~RPS, the lowest P90 at three of four rates (0.5--2.0~RPS),
and the lowest P99 at 0.5 and 1.0~RPS.
The middle row reports ToolBench, a causal multi-round tool-use workload (60
sessions, 248 rounds).  At 0.5 and 1 RPS all arms are within 4~ms on P50, and
at 2 RPS \ours{} and Fixed 1024 are tied at the top while the larger fixed
chunks and SGLang-Dyn trail on P90/P99.  At 3 RPS \ours{} has the lowest P50
and P99, reducing P50 by up to 7.6\% and P99 by up to 31.2\% relative to the
strongest baseline.  Prefix-cache hit rates are 50.3\% for ShareGPT and
60.3--60.7\% for ToolBench.

\begin{figure*}[t]
\centering
\includegraphics[width=\textwidth]{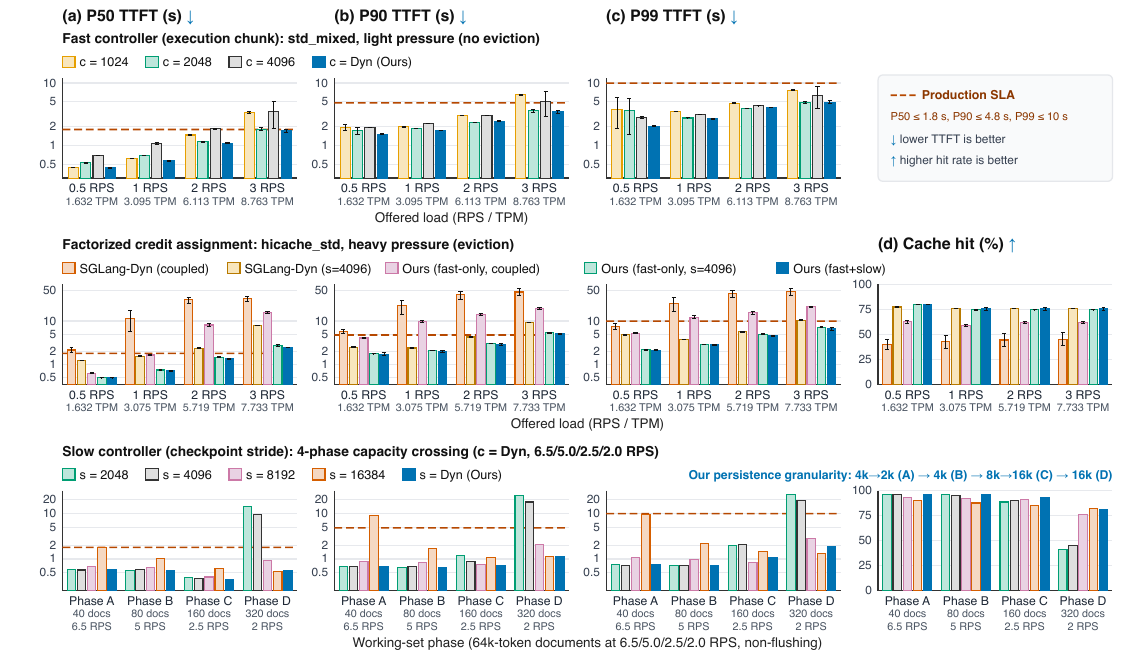}
\caption{Controller ablation across execution, credit assignment, and persistence (log TTFT scale).}
\label{fig:ablation-bars}
\end{figure*}

\begin{figure*}[t]
\centering
\includegraphics[width=\textwidth]{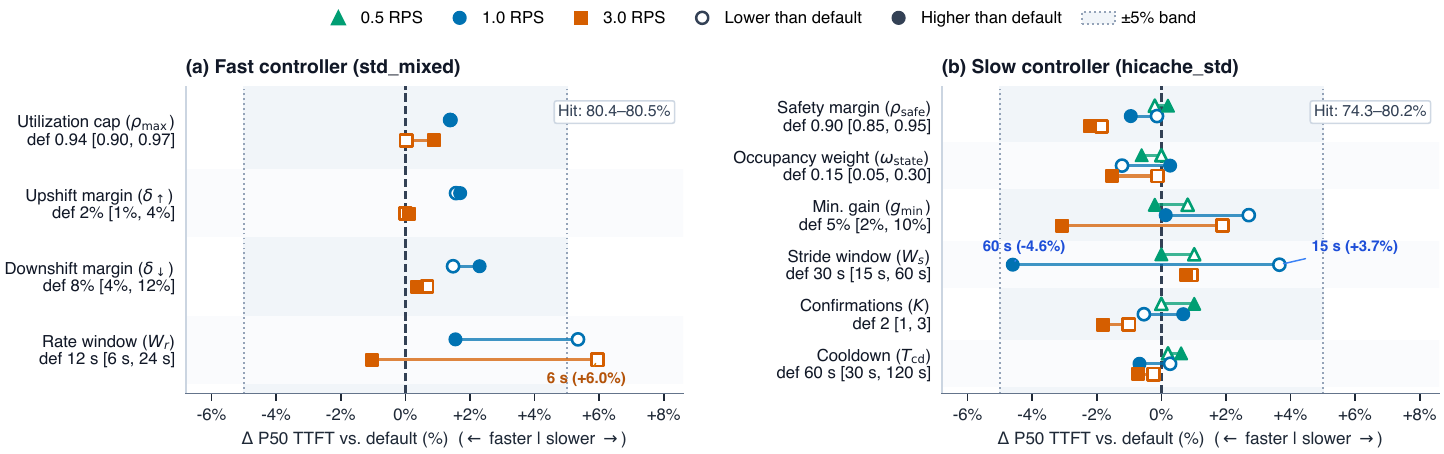}
\caption{One-at-a-time (OAT) hyperparameter sensitivity of both controllers around default settings.}
\label{fig:sensitivity-oat}
\end{figure*}

\paragraph{Production-trace workloads.}
Figure~\ref{fig:lowpressure-main} (bottom) reports \texttt{std\_mixed} under light memory pressure.  No fixed chunk size wins everywhere:
Fixed 1024 is competitive at light load, while Fixed 2048 is strongest at
the highest rate.  \ours{} tracks this shift, staying second-best on P50 at all
four rates (within 0.8--6.7\% of the per-rate best fixed chunk) and best on P90
at three of four rates, reducing P50 TTFT by 29--42\%
relative to SGLang-Dyn, with a prefix-cache hit rate of 80.5--82.2\%.  The
remaining two light-pressure mixtures (\texttt{agent\_burst} and
\texttt{rag\_heavy}, six operating points, Appendix~\ref{app:additional-results}, Figure~\ref{fig:lowpressure-extra}) show the same trend and are
included in the 29-point aggregate of Figure~\ref{fig:geomean-ratio}.  Under eviction stress (Figure~\ref{fig:table3-evict}; Appendix Table~\ref{tab:main-workload-results}), coupled checkpointing dominates.  Small fixed chunks create dense checkpoints that are evicted before
reuse, so Fixed 1024 and Fixed 2048 fall to 12--17\% and 31--36\% hit rate and
reach tens of seconds of TTFT.  SGLang-Dyn, which also emits small chunks,
retains only 40--48\%.  By decoupling the stride, \ours{} keeps a 75--87\% hit
rate and achieves the best P50 at all seven points, $4.4$--$38.6\times$ lower
than SGLang-Dyn (an end-to-end gain over coupled baselines that we factorize
into decoupling, fast execution control, and slow stride control in
Section~\ref{sec:ablation}).

\paragraph{Mixed agentic-flood trace.}
To check that this ordering is not specific to the synthetic mixtures above,
we evaluate a constructed stress trace built from public data: 100 SWE-agent
trajectories each issue three causal rounds at 2~req/s, 50 distinct LongBench
documents~\citep{bai2024longbench} arrive as a 50-request flood at 1~req/s for
50~s (about 0.81M prompt tokens), and the trajectories then resume for two
more rounds (Figure~\ref{fig:mixed-flood}).  Under light memory pressure the
flood erases the SWE prefix states only when checkpointing is coupled to
small chunks: in \texttt{SWE r4}, cache hit rate drops from 81\% to 31.3\% for Fixed 1024 and 47.1\% for Fixed 2048 and still lags in \texttt{SWE r5} (76.5\%/78.3\%), while \ours{}, Fixed 4096, and SGLang-Dyn keep 85.4\% in \texttt{SWE r4} and 83.7\% in \texttt{SWE r5}.  \ours{} achieves the lowest P50/P90 TTFT in
every phase except \texttt{SWE pre} (where Fixed 1024 leads by 12~ms; after the flood, \ours{} reaches 668 vs.\ 850 and 838~ms for SGLang-Dyn and Fixed 4096) and $2.5$--$2.6\times$
lower flood-phase P50 TTFT than SGLang-Dyn and Fixed 4096 (832 vs.\ 2{,}081 and
2{,}150~ms), whose chunk size grows to 3--4k tokens during the flood.

\subsection{Ablation}
\label{sec:ablation}

\begin{figure*}[t]
\centering
\includegraphics[width=\textwidth]{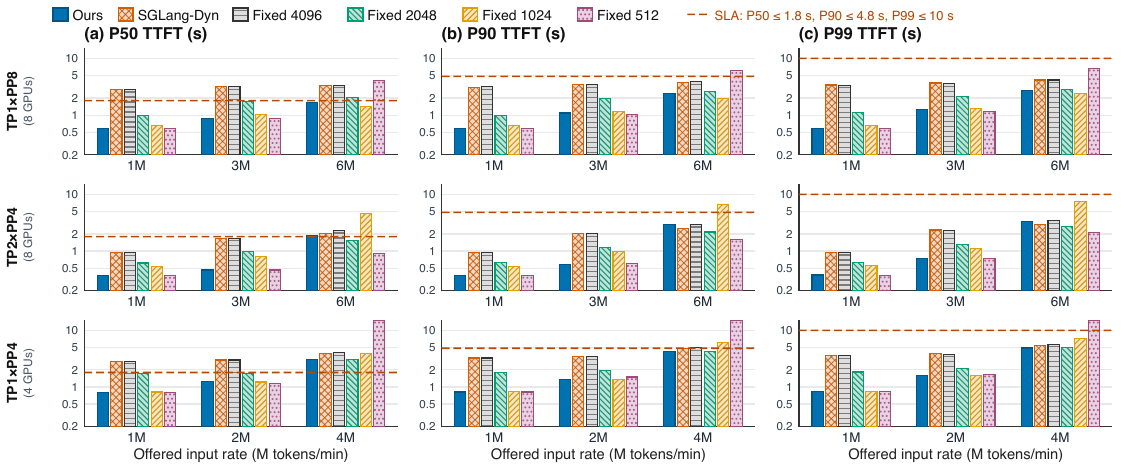}
\caption{Dense Qwen2.5-14B-Instruct-AWQ generalization across SLA-feasible rates (log scale).}
\label{fig:dense-generalization}
\end{figure*}

\paragraph{Controller ablation.}
Figure~\ref{fig:ablation-bars} isolates each mechanism of \ours{}.
Under light memory pressure on \texttt{std\_mixed} (top),
no state is evicted and all arms hold identical 80.5--82.2\% cache hit rates;
Fixed 1024 leads at 0.5--1.0~RPS, Fixed 2048 takes over at 2.0--3.0~RPS, and
\ours{} tracks the crossover.
Under heavy memory pressure on \texttt{hicache\_std} (middle), we factorize
the end-to-end speedup into three separate contributions (full chunk--stride
matrix in Appendix Table~\ref{tab:fast-controller-ablation}):
(1)~\emph{static decoupling alone} (adding $s{=}4096$ to SGLang-Dyn) raises hit
rates from 40.2--45.2\% to 75.8--77.4\% and cuts P50 TTFT by
$1.74$--$12.95\times$ (32.56\,s to 7.92\,s at 3~RPS);
(2)~\emph{the fast execution controller under identical $s{=}4096$ decoupling}
(\ours{} (fast-only, $s{=}4096$) vs.\ SGLang-Dyn ($s{=}4096$)) cuts P50 by an
additional $1.61$--$2.92\times$ (7.92\,s to 2.72\,s at 3~RPS), because our
profiled load-aware selector avoids SGLang-Dyn's queue-agnostic chunk sizing
even when both share the same checkpoint stride;
and (3)~\emph{the slow persistence controller} trims steady-state P50 by a
further 0.4--9.7\% on \texttt{hicache\_std} (giving \ours{} a
$1.75$--$3.23\times$ speedup over decoupled SGLang-Dyn, $s{=}4096$).
To stress-test the slow controller across changing working sets,
Figure~\ref{fig:ablation-bars} (bottom) evaluates \ours{} over the four-stride
lattice $\mathcal{S}_4 = \{2{,}048, 4{,}096, 8{,}192, 16{,}384\}$ against all
four static decoupled strides ($c=\mathrm{Dyn}$) across four causal
non-flushing phases whose offered load decreases from 6.5 to 2.0~RPS as the
working set grows from 40 to 320 64k-token documents (1,715 host state slots;
Appendix~\ref{app:capcross-4stride}, Table~\ref{tab:capcross-4stride}).
No static stride wins everywhere: Fixed $s{=}2{,}048$ and $4{,}096$ lead in
Phases~A--B but their P90 degrades in Phase~C and they collapse in Phase~D
(hit rates under 46\%, P50 above 9.6~s); Fixed $s{=}8{,}192$ lags in
Phases~A--B and suffers Phase~D tail degradation; Fixed $s{=}16{,}384$ leads
in Phase~D only by paying up to $13\times$ higher P90 in Phase~A from
alignment recomputation.
In one causal run, \ours{} traverses all four strides ($4{,}096 \to 2{,}048$ in
Phase~A via \texttt{candidate\_cost}, $2{,}048 \to 4{,}096$ at Phase~B via
\texttt{capacity\_feasibility}, and $4{,}096 \to 8{,}192 \to 16{,}384$ through
Phase~C via \texttt{capacity\_feasibility} and
\texttt{observed\_capacity\_pressure}), achieving the best 4-phase mean hit
rate (91.50\%) and the lowest P50/P90: $5.50\times$/$6.34\times$ faster than
Fixed $s{=}4{,}096$, and 30.7\%/75.1\% lower P90 than $s{=}8{,}192$ and
$s{=}16{,}384$.

\paragraph{Hyperparameter sensitivity.}
We also run a 57-run one-at-a-time (OAT) sensitivity sweep around the defaults (Figure~\ref{fig:sensitivity-oat}; Appendix Table~\ref{tab:sensitivity-oat}): 55 of 57 runs stay within $\pm 5\%$ of default P50 TTFT, with stable hit rates, zero errors, and zero PP relay fallbacks.  Varying the four fast-controller parameters across 9
settings on \texttt{std\_mixed} (1.0 and 3.0~RPS) keeps P50 TTFT within
548--577~ms at 1.0~RPS and 1{,}797--1{,}923~ms at 3.0~RPS ($-1.0\%$ to $+6.0\%$,
with only the short 6\,s rate window exceeding $+2.3\%$, at $+5.3\%$ and $+6.0\%$) while holding an
80.4--80.5\% hit rate.  Varying the six slow-controller parameters across 13
settings on \texttt{hicache\_std} (0.5, 1.0, and 3.0~RPS) keeps P50 within
0.488--0.496\,s ($\pm 1.0\%$), 0.705--0.766\,s ($-4.6\%$ to $+3.7\%$), and
2.401--2.524\,s ($-3.1\%$ to $+1.9\%$), preserving 74.3--80.2\% hit rates.

\paragraph{Study of Marconi and \ours{}.}
Marconi~\citep{pan2025marconi} targets admission and utility-aware eviction of
existing checkpoints without modeling execution chunks or periodic strides, and
is complementary to our controller.  In a calibrated trace-driven simulation
(Appendix~\ref{app:marconi-comparison}, Table~\ref{tab:marconi-comparison}),
branch-only Marconi drops to 49.1\%--59.2\% hit rate on partial-prefix
long-document traces, whereas grafting Marconi's eviction onto fixed fine
strides incurs $1.7$--$3.6\times$ more writes and $2.7$--$7.4\times$ more
evictions than \ours{}~+~LRU.  Pairing \ours{} with slot-adapted Marconi
eviction reaches 90.5\%--92.1\% hit rate at the lowest churn, confirming
orthogonality.

\subsection{Scheduler Overhead}
\label{sec:scheduler-overhead}

Table~\ref{tab:scheduler-overhead-micro} reports controller cost inside the
SGLang container.  The execution selector takes 2.03, 3.02, and 7.14~$\mu$s per
decision with 1, 4, and 16 queued requests, and the persistence selector
2.96~$\mu$s per 30-second window.  Offline profiling dominates cold start
(61--64~s), followed by 2--3~s to service readiness.

\begin{table}[t]
\centering
\footnotesize
\setlength{\tabcolsep}{2pt}
\begin{tabular*}{\columnwidth}{@{\extracolsep{\fill}}lr@{}}
\toprule
\textbf{Component} & \textbf{Cost} \\
\midrule
\texttt{ChunkSizePredictor} (per call) & 1.11~$\mu$s \\
Execution selector (1/4/16 waiting) & 2.03/3.02/7.14~$\mu$s \\
Persistence selector (per 30\,s win.) & 2.96~$\mu$s \\
Cold start, init $\to$ profile ready & 61--64~s (64~s off) \\
Cold start, profile $\to$ server ready & 2--3~s \\
\bottomrule
\end{tabular*}
\caption{Scheduler cost measured inside the SGLang container.}
\label{tab:scheduler-overhead-micro}
\end{table}

\subsection{Generalization to Dense Models}
\label{sec:dense-generalization}

To test transfer beyond hybrid models, we evaluate dense Qwen2.5-14B-Instruct-AWQ across two 8-GPU configurations (pure pipeline TP1$\times$PP8 and hybrid TP2$\times$PP4) and one 4-GPU configuration (pure pipeline TP1$\times$PP4) using the same prewarm protocol and 24k-shared / 4k-private stream, isolating execution chunking (Figure~\ref{fig:dense-generalization}).

Our controller selects near-optimal chunks across all three parallelism regimes,
automatically pruning the 7-bucket startup grid (512--8{,}192) to the hardware
frontier.  To separate grid coverage from dynamic adaptation, we include
Fixed~512 alongside Fixed~1024/2048/4096 and SGLang-Dyn.
On TP1$\times$PP8, \ours{} matches Fixed~512 at low load (1--3M TPM, within
1\% on P50 while $3.65$--$4.96\times$ faster than SGLang-Dyn and Fixed~4096),
stays within the 1.8\,s P50 SLA at 6M TPM ($2.49\times$ faster than Fixed~512,
which already exceeds the P50/P90 SLA at 4.11/6.07\,s, and $2.00$--$2.05\times$
faster than SGLang-Dyn and Fixed~4096), and upshifts at 9--12M TPM to avoid
small-chunk queueing collapse ($2.11$--$3.79\times$ faster than Fixed~512,
$1.24$--$1.55\times$ faster than Fixed~1024, and within $1.5\%$ of Fixed~4096).
The same crossover holds on TP2$\times$PP4: \ours{} matches Fixed~512 at 1--3M
TPM ($2.52$--$3.64\times$ faster than SGLang-Dyn and Fixed~4096), transitions
conservatively at 6M TPM (where Fixed~512 still benefits from lower pipeline
bubbles), and avoids small-chunk saturation at 9--12M TPM ($1.15$--$1.28\times$
faster than Fixed~512, $1.69$--$2.35\times$ faster than Fixed~1024, and within
$1.1\%$ of Fixed~4096).  On TP1$\times$PP4, \ours{} matches Fixed~512 and
Fixed~1024 at 1--2M TPM ($2.43$--$3.49\times$ faster than SGLang-Dyn and
Fixed~4096), achieves the lowest latency of all arms at 4M TPM---where
Fixed~512 collapses to 19.34/32.72\,s P50/P90 ($6.30\times$/$7.76\times$
slower than \ours{})---and tracks Fixed~4096 within $3.0\%$ at 6--8M TPM
($1.80$--$2.03\times$ faster than Fixed~512).  Thus, the advantage of \ours{}
comes from dynamically moving across the candidate grid as load shifts, rather
than from access to the 512-token bucket alone.

\section{Related Work}
\label{sec:related-work}

\paragraph{Chunked prefill and dynamic chunking.}
Production engines~\citep{agrawal2024sarathi,kwon2023vllm,zheng2024sglang}
typically expose the prefill chunk size as a static parameter; SGLang's dynamic
policy fits a dense-attention quadratic model to a fixed target latency
(Section~\ref{sec:introduction}) without accounting for queue load or hybrid
state persistence.  FlowPrefill~\citep{hsieh2026flowprefill} separates
preemption granularity from scheduling frequency via operator-level preemption
and event-driven scheduling to mitigate head-of-line blocking under
heterogeneous TTFT SLOs, whereas our execution controller targets
pipeline-parallel prefill and selects among offline-profiled candidates using
pending uncached work and pipeline drain cost (Eq.~\ref{eq:fast-objective}).

\paragraph{SLO-driven chunking in colocated serving.}
\citet{hwang2026revisiting} select chunks online for colocated serving to keep
mixed prefill--decode iterations within a TPOT SLO.  In PD-disaggregated
prefill, no decode tokens share the iteration and an undersized chunk hurts
utilization and queue drain rather than latency; without decode tokens, this
upper bound reduces to a load-independent per-step latency cap like
SGLang-Dyn.

\paragraph{Hybrid execution and recurrent-state persistence.}
Linear-attention layers update state in place, so prefixes are reusable only at
saved checkpoints.  Recent work studies model--runtime co-design to adapt
Attention--SSM layer layouts per request~\citep{chen2026morph}, or decides
which checkpoints to retain~\citep{pan2025marconi}, compress~\citep{prefixchain2026},
or version across branches~\citep{statecake2026}.  Closest to our persistence
axis, FlashStates~\citep{flashstates2026} enables arbitrary-position
checkpointing (such as prompt and turn boundaries) and groups each recurrent
checkpoint with its supporting KV blocks for cost-aware admission and eviction
in agentic serving.  In contrast, \ours{} operates on unmodified hybrid models,
decouples pipeline-parallel execution chunking (\cexec{}) from periodic
checkpoint placement (\sckpt{}), and adapts \sckpt{} online to host state-pool
capacity and observed prefix reuse---making it complementary to retention and
joint-eviction policies such as Marconi and FlashStates.

\section{Conclusion}
\label{sec:conclusion}

Chunked pipeline-parallel prefill of hybrid LLMs ties two
granularities to one parameter: the execution chunk, whose best value depends
on load, and the recurrent-state checkpoint stride, which depends on
state-pool capacity and prefix reuse.  Our two-timescale scheduler decouples
them with a fast execution-chunk controller and a slow checkpoint-stride
controller.  On eight PCIe-only Pro6000D GPUs serving GLM-5.3-Flash, it stays
within $1.02\times$ of the per-point best TTFT across P50, P90, and P99 ($1.01\times$ at P50) across 29 operating points
and is $1.44$--$2.89\times$ faster than Fixed 4096, Fixed 2048, Fixed 1024,
and SGLang's dynamic chunking ($2.48\times$) in geometric mean.  As hybrid models spread, the
two should be scheduled separately.

\section*{Limitations}
\label{sec:limitations}

\paragraph{Hardware coverage.}
All experiments run on one eight-GPU Pro6000D node with PCIe-only
interconnect; we have not evaluated other PCIe-only accelerators or
multi-node prefill.  Profiling $T(c)$ adapts the controller to the hardware,
but gains may differ under other compute-to-bandwidth ratios.

\paragraph{Discrete, offline-profiled candidates.}
Both controllers select from discrete sets---Pareto-pruned execution
chunks $\mathcal{C}=\{1{,}024, 2{,}048, 4{,}096\}$ (spanning the hardware
throughput--bubble knee in Table~\ref{tab:pp-profile}) and checkpoint
strides (default $\{4{,}096, 8{,}192\}$ in the main matrix, and extended to
$\{2{,}048, 4{,}096, 8{,}192, 16{,}384\}$ in Section~\ref{sec:ablation})---using startup profiling and fixed offline
thresholds.  Because the scheduler neither searches outside these sets nor
re-profiles online, its gains come from tracking load and decoupling
persistence rather than surpassing the best fixed candidate at a single
point, and persistent stage-latency shifts are not tracked.

\paragraph{Prefill-only scope.}
Our scheduler targets the prefill instance of a PD-disaggregated deployment
and does not address colocated serving with decode-bound mixed iterations
(Section~\ref{sec:related-work}); extending decoupled chunk and stride
control to colocated TPOT-constrained scheduling is future work.

\bibliography{references}
\onecolumn
\appendix
\raggedbottom
\setlength{\intextsep}{8pt plus 2pt minus 2pt}

\section{Implementation Details}
\label{app:implementation}

We implement both controllers inside the prefill scheduler of SGLang v0.5.23.
Pipeline stages publish rank-wise state-pool telemetry via shared memory;
stage PP0 aggregates the rank-wise maxima, runs the controllers, and propagates
decisions along the pipeline.  Table~\ref{tab:impl-params} lists the
parameters used in Section~\ref{sec:evaluation}.

\paragraph{Fast controller.}
The deployed candidate chunks are 1,024, 2,048, 3,072, and 4,096 tokens, from
which startup profiling prunes 3,072 (Pareto-dominated by 2,048) to leave
$\{1{,}024, 2{,}048, 4{,}096\}$.  Extended profiling across 512--16,384 tokens
(Table~\ref{tab:pp-profile}) confirms that this range captures the hardware's
throughput--bubble knee: 512 drops throughput by 29.5\% for only 65\,ms less
bubble, 2,048--4,096 already reach 96--98\% of peak throughput, 8,192 adds
only 2.1\% throughput while nearly doubling the bubble to 1.42\,s, and
12,288--16,384 are strictly Pareto-dominated (with 16,384 OOMing on PP1 at
$\text{mem\_fraction\_static}=0.82$).  The uncached arrival rate $\hat{\lambda}$ is
estimated over a 12\,s wall-clock sliding window of newly observed uncached
prompt tokens (probing up to 16 waiting requests per step, with host-cache
hit lengths aligned to the active checkpoint stride).  The utilization cap
$\rho_{\max}$ in the feasibility test is 0.94, with no separate token-backlog
override beyond Eq.~\ref{eq:fast-objective} and feasibility.  An upshift
applies once the cost advantage exceeds $\delta_{\uparrow} = 2\%$, while a
downshift requires $\delta_{\downarrow} = 8\%$ sustained over a
hardware-calibrated hold period $P\,T(c)$ ($\approx 0.83\,\text{s}$ at 4,096
tokens) before committing at a safe chunk boundary.

\paragraph{Slow controller.}
The controller evaluates a stride every $W_s = 30\,\text{s}$ window over
rank-wise snapshots using stride candidates 4,096 and 8,192 (initial stride
4,096).  The proactive capacity guard enforces a target headroom
$\rho_{\mathrm{safe}} = 0.90$ on $\widehat{o}(s)$ and floors $\widehat{o}(s)$
from physical pool occupancy when rank-max $o_{\mathrm{state}} \ge
\rho_{\mathrm{safe}}$ coincides with sustained evictions
($\Delta e_{\mathrm{state}} \ge 5$ and $\ge 0.5$ evictions/request) or
multi-stride eviction-hole fraction $\ge 5\%$; infeasible strides upshift
immediately.  When the current stride is feasible, Eq.~\ref{eq:slow-objective}
uses occupancy weight $\omega_{\mathrm{state}} = 0.15$ and minimum predicted
gain $g_{\min} = 5\%$, requiring at least 8 requests, no active eviction churn
($\le 2.0$ evictions/request and $< 5\%$ holes), and $K = 2$ consecutive
confirming windows before committing.  Each switch is followed by a
$T_{\mathrm{cd}} = 60\,\text{s}$ cooldown, and decisions hold under host KV
pressure ($o_{\mathrm{kv}} \ge 0.85$).

\begin{table}[H]
\centering
\scriptsize
\setlength{\tabcolsep}{2.5pt}
\begin{tabular*}{\textwidth}{@{\extracolsep{\fill}}lr@{\hspace{10pt}}lr@{}}
\toprule
\textbf{Parameter} & \textbf{Value} & \textbf{Parameter} & \textbf{Value} \\
\midrule
\multicolumn{2}{@{}l}{\textit{Fast execution controller}} & \multicolumn{2}{l@{}}{\textit{Slow persistence controller}} \\
Candidate chunks (tokens) & 1,024 / 2,048 / 4,096 & Stride candidates / initial (tokens) & 4,096, 8,192 / 4,096 \\
Arrival-rate window $W_r$ & 12\,s & Window / confirmations / cooldown & 30\,s / 2 / 60\,s \\
Downshift hold period & auto ($P\,T(c)$) & Safety margin $\rho_{\mathrm{safe}}$ & 0.90 \\
Max probed waiting reqs & 16 & Occupancy weight $\omega_{\mathrm{state}}$ & 0.15 \\
Utilization cap $\rho_{\max}$ & 0.94 & Min.\ predicted gain $g_{\min}$ & 5\% \\
Upshift / downshift margin ($\delta_{\uparrow}/\delta_{\downarrow}$) & 2\% / 8\% & Observed-pressure guard & $o_{\mathrm{state}}\!\ge\!\rho_{\mathrm{safe}}$ with evict/hole \\
\multicolumn{2}{@{}l}{\textit{Serving stack}} & Min.\ reqs / KV-pressure hold & $\ge 8$ / $o_{\mathrm{kv}} \ge 0.85$ \\
Engine / Parallelism / Write policy & SGLang v0.5.23 / PP8 / write-back & Eviction-churn cap (evict/req, hole) & $\le 2.0$, $< 5\%$ \\
\bottomrule
\end{tabular*}
\caption{Controller parameters used in the main evaluation.}
\label{tab:impl-params}
\end{table}

\begin{table}[H]
\centering
\scriptsize
\setlength{\tabcolsep}{6pt}
\renewcommand{\arraystretch}{1.05}
\begin{tabular}{rrrrrl}
\toprule
Chunk (tokens) & Stage latency (ms) & Pipeline bubble (ms) & Throughput (k tok/s) & \% of peak & Operating regime \\
\midrule
512 & 22.5 & 158 & 22.7 & 56.1\% & Launch-bound ($-29.5\%$ vs.\ 1,024) \\
\textbf{1,024} & \textbf{31.8} & \textbf{222} & \textbf{32.2} & \textbf{79.7\%} & \textbf{Active Pareto frontier} \\
\textbf{2,048} & \textbf{52.5} & \textbf{368} & \textbf{39.0} & \textbf{96.4\%} & \textbf{Active Pareto frontier} \\
3,072$^{\dagger}$ & 80.4 & 563 & 38.2 & 94.5\% & Pruned (dominated by 2,048) \\
\textbf{4,096} & \textbf{103.4} & \textbf{724} & \textbf{39.6} & \textbf{97.9\%} & \textbf{Active Pareto frontier} \\
6,144 & 154.7 & 1,083 & 39.7 & 98.2\% & Saturated ($+0.3\%$ tok/s, $+50\%$ bubble) \\
8,192 & 202.5 & 1,418 & 40.5 & 100.0\% & Saturated ($+2.1\%$ tok/s, $1.96\times$ bubble) \\
12,288$^{\dagger}$ & 313.9 & 2,197 & 39.1 & 96.8\% & Dominated by 4,096 \\
16,384$^{\dagger}$ & 424.9 & 2,974 & 38.6 & 95.3\% & Dominated by 2,048; OOM at 0.82 \\
\bottomrule
\end{tabular}
\caption{Startup profile on eight Pro6000D stages (three-run mean at $\text{mem\_fraction\_static}=0.45$; spread $<0.5\%$; within $0.3\,\text{ms}$ of 0.82 for 512--8,192). $^{\dagger}$Pareto-dominated and pruned.}
\label{tab:pp-profile}
\end{table}

\paragraph{Closed-form estimators for $\mathcal{D}$, $\widehat{o}(s)$, and $R(s)$.}
\label{app:slow-estimators}
Without external document IDs, the slow controller identifies each admitted
request $q$ of prompt length $L_q \ge 64$ using a prefix fingerprint
$k(q) = h(\mathrm{ids}_q[:\min(L_q, 1024)])$.  When a multi-turn session
grows past 1,024 tokens with matched KV prefix $\ell^{\mathrm{kv}}_q \in [64, 1024)$
and $\ell^{\mathrm{kv}}_q < L_q$, the prior short-prefix key
$h(\mathrm{ids}_q[:\ell^{\mathrm{kv}}_q])$ is merged into $k(q)$ so the
growing conversation is not double-counted.  The working set $\mathcal{D}_t$
retains keys active within the sliding horizon
$H = \max(120\,\text{s}, 4W_s)$ (120\,s at default $W_s = 30\,\text{s}$),
recording $|d| = \max_{q \in d} L_q$ and base occupancy
$\widehat{o}_{\mathrm{base}}(s) = C_{\mathrm{state}}^{-1}\sum_{d \in \mathcal{D}_t} \max(1, \lceil |d|/s \rceil)$.
When physical pool occupancy $o_{\mathrm{state}} \ge \rho_{\mathrm{safe}}$
coincides with sustained evictions ($\Delta e_{\mathrm{state}} \ge 5$ and
$\Delta e_{\mathrm{state}}/N_w \ge 0.5$) or eviction-hole fraction $\ge 5\%$,
the controller applies the physical occupancy floor
\begin{equation}
\widehat{o}(s) = \max\!\left(\widehat{o}_{\mathrm{base}}(s),\; o_{\mathrm{state}}\,\frac{s_{\mathrm{cur}}}{s}\right).
\label{eq:occ-floor}
\end{equation}

For each request $q$ in window $w$ with KV prefix match $\ell^{\mathrm{kv}}_q > 0$
and reusable recurrent-state match $\ell^{\mathrm{state}}_q$, let
$g_q = \max(0, \ell^{\mathrm{kv}}_q - \ell^{\mathrm{state}}_q)$.  Requests
with $g_q > s_{\mathrm{cur}}$ are classified as eviction holes (counted toward
the hole guard rather than alignment cost).  Over the remaining matched
requests $\mathcal{Q}_w = \{q \in w : \ell^{\mathrm{kv}}_q > 0,\; g_q \le s_{\mathrm{cur}}\}$,
the counterfactual alignment residual for any candidate $s$ on the nested
power-of-two stride lattice is accumulated online in $O(|\mathcal{S}|)$ space:
\begin{equation}
r_q(s) = \begin{cases}
g_q, & s = s_{\mathrm{cur}}, \\
g_q \bmod s, & s < s_{\mathrm{cur}}, \\
g_q + \min\!\left(\ell^{\mathrm{state}}_q,\; \lfloor (s - s_{\mathrm{cur}})/2 \rfloor\right), & s > s_{\mathrm{cur}}.
\end{cases}
\label{eq:counterfactual-residual}
\end{equation}
To keep the reuse forecast independent of state-pool eviction, intrinsic
prefix reuse is tracked from KV match lengths via a window-level EWMA with
$\alpha = 0.5$:
\begin{equation}
u_w = \frac{\sum_{q \in w} \ell^{\mathrm{kv}}_q}{\max(1, \sum_{q \in w} L_q)}, \qquad
\widehat{u}_w = \alpha u_w + (1 - \alpha)\widehat{u}_{w-1},
\label{eq:reuse-ewma}
\end{equation}
initialized with $\widehat{u}_0 = u_0$.  Normalizing by window uncached work
$U_w = \sum_{q \in w} \max(1, L_q - \ell^{\mathrm{state}}_q)$ yields the
alignment residual term in Eq.~\ref{eq:slow-objective}:
\begin{equation}
R(s) = \frac{\max(0.05,\, \widehat{u}_w)\,\sum_{q \in \mathcal{Q}_w} r_q(s)}{U_w}.
\label{eq:residual-norm}
\end{equation}

\section{Additional Experimental Results}
\label{app:additional-results}

\begin{figure}[H]
\centering
\includegraphics[width=\textwidth]{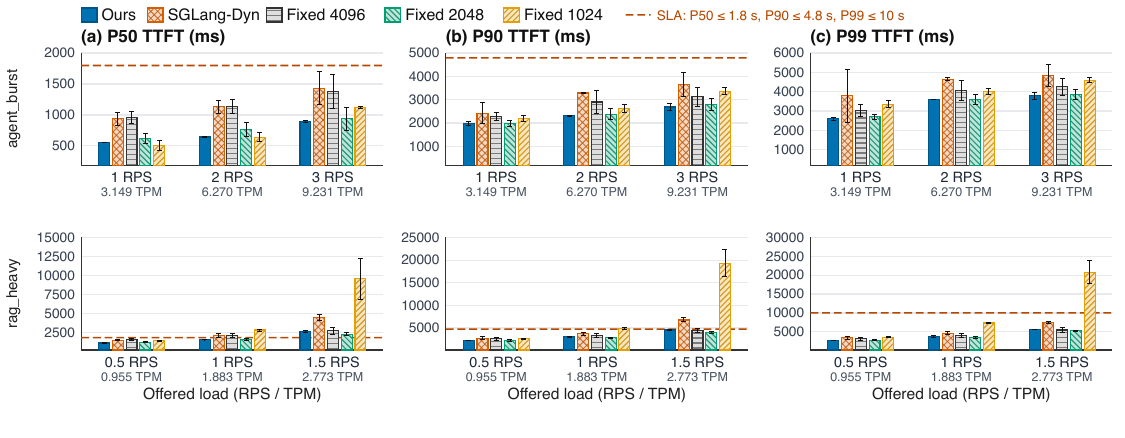}
\caption{Additional light-pressure production-trace workloads.}
\label{fig:lowpressure-extra}
\end{figure}

This appendix provides additional experimental results referenced in
Section~\ref{sec:evaluation}: the remaining light-pressure synthetic workloads
(\texttt{agent\_burst} and \texttt{rag\_heavy}, Figure~\ref{fig:lowpressure-extra}),
the numerical eviction-stress results (Table~\ref{tab:main-workload-results}),
the full chunk--stride ablation matrix under heavy memory pressure
(Table~\ref{tab:fast-controller-ablation}), the full OAT hyperparameter
sensitivity sweep (Table~\ref{tab:sensitivity-oat}), a four-stride
multi-regime capacity-crossing study (Section~\ref{app:capcross-4stride},
Table~\ref{tab:capcross-4stride}), and a trace-driven comparison and
orthogonality study with Marconi eviction
(Section~\ref{app:marconi-comparison}, Table~\ref{tab:marconi-comparison}).

\begin{table}[H]
\centering
\scriptsize
\setlength{\tabcolsep}{2.2pt}
\renewcommand{\arraystretch}{1.08}
\resizebox{\textwidth}{!}{%
\begin{tabular}{lcccc}
\toprule
\textbf{Configuration} & \shortstack{\textbf{0.5 RPS}\\\textbf{1.632 TPM}} & \shortstack{\textbf{1 RPS}\\\textbf{3.075 TPM}} & \shortstack{\textbf{2 RPS}\\\textbf{5.719 TPM}} & \shortstack{\textbf{3 RPS}\\\textbf{7.733 TPM}} \\
\midrule
\multicolumn{5}{l}{\textbf{\texttt{hicache\_std} (heavy memory pressure / eviction stress)}} \\
\ours & \shortstack{\textbf{0.493}$\pm$0.003/\textbf{1.710}$\pm$0.132/\textbf{2.138}$\pm$0.059\\80.06$\pm$0.13\%} & \shortstack{\textbf{0.724}$\pm$0.015/\textbf{2.017}$\pm$0.091/\textbf{2.813}$\pm$0.027\\75.46$\pm$1.32\%} & \shortstack{\textbf{1.355}$\pm$0.029/\textbf{2.854}$\pm$0.144/\textbf{4.598}$\pm$0.162\\75.50$\pm$1.28\%} & \shortstack{\textbf{2.453}$\pm$0.010/\underline{5.068}$\pm$0.130/\underline{6.618}$\pm$0.459\\75.55$\pm$1.34\%} \\
SGLang-Dyn & \shortstack{2.159$\pm$0.269/5.763$\pm$0.680/7.453$\pm$1.174\\40.24$\pm$5.12\%} & \shortstack{11.569$\pm$5.734/22.301$\pm$8.146/25.769$\pm$9.099\\42.59$\pm$6.68\%} & \shortstack{30.753$\pm$5.035/40.092$\pm$7.986/42.927$\pm$8.040\\44.32$\pm$6.34\%} & \shortstack{32.560$\pm$4.019/46.662$\pm$8.396/48.234$\pm$8.353\\45.18$\pm$6.68\%} \\
Fixed 1024 & \shortstack{3.863$\pm$0.224/6.925$\pm$0.540/8.830$\pm$0.558\\12.42$\pm$2.66\%} & \shortstack{40.070$\pm$0.352/48.998$\pm$2.880/51.938$\pm$2.075\\12.20$\pm$2.78\%} & \shortstack{61.786$\pm$0.416/77.022$\pm$0.420/78.748$\pm$0.192\\12.20$\pm$2.78\%} & \shortstack{67.327$\pm$2.368/78.708$\pm$0.820/81.225$\pm$1.358\\11.87$\pm$2.22\%} \\
Fixed 2048 & \shortstack{2.151$\pm$0.178/4.364$\pm$0.481/5.944$\pm$0.650\\31.86$\pm$3.40\%} & \shortstack{14.447$\pm$1.629/23.894$\pm$1.459/25.185$\pm$1.069\\30.99$\pm$2.22\%} & \shortstack{34.908$\pm$1.923/43.365$\pm$1.981/45.302$\pm$2.213\\33.58$\pm$2.21\%} & \shortstack{35.753$\pm$1.998/51.743$\pm$3.590/53.023$\pm$3.606\\34.01$\pm$2.96\%} \\
Fixed 4096 & \shortstack{\underline{1.051}$\pm$0.110/\underline{2.036}$\pm$0.199/\underline{2.647}$\pm$0.343\\80.13$\pm$0.05\%} & \shortstack{\underline{1.382}$\pm$0.278/\underline{2.456}$\pm$0.360/\underline{3.218}$\pm$0.296\\75.55$\pm$1.49\%} & \shortstack{\underline{1.931}$\pm$0.408/\underline{4.118}$\pm$0.884/6.825$\pm$1.743\\75.56$\pm$1.48\%} & \shortstack{\underline{2.770}$\pm$0.509/\textbf{4.721}$\pm$0.534/\textbf{6.451}$\pm$0.445\\75.56$\pm$1.48\%} \\
Fixed 8192 & \shortstack{1.813$\pm$0.311/3.092$\pm$0.396/4.418$\pm$0.590\\78.13$\pm$0.04\%} & \shortstack{1.973$\pm$0.742/3.435$\pm$0.739/4.368$\pm$0.703\\79.07$\pm$1.93\%} & \shortstack{3.242$\pm$0.904/4.208$\pm$0.913/\underline{5.589}$\pm$0.790\\77.22$\pm$0.34\%} & \shortstack{4.115$\pm$1.045/6.648$\pm$1.153/7.671$\pm$1.274\\77.22$\pm$0.34\%} \\
\midrule
\multicolumn{5}{l}{\textbf{\texttt{hicache\_agent} (heavy memory pressure / eviction stress)}} \\
\textbf{Configuration} & --- & \shortstack{\textbf{1 RPS}\\\textbf{3.346 TPM}} & \shortstack{\textbf{2 RPS}\\\textbf{6.375 TPM}} & \shortstack{\textbf{3 RPS}\\\textbf{8.375 TPM}} \\
\midrule
\ours & --- & \shortstack{\textbf{0.544}$\pm$0.010/\textbf{1.459}$\pm$0.090/\textbf{2.605}$\pm$0.053\\87.13$\pm$0.16\%} & \shortstack{\textbf{0.787}$\pm$0.008/\textbf{2.013}$\pm$0.028/\textbf{3.586}$\pm$0.015\\87.26$\pm$0.09\%} & \shortstack{\textbf{1.187}$\pm$0.062/\textbf{2.741}$\pm$0.142/\textbf{3.909}$\pm$0.122\\87.16$\pm$0.18\%} \\
SGLang-Dyn & --- & \shortstack{10.087$\pm$6.370/22.894$\pm$8.978/28.255$\pm$9.206\\44.88$\pm$5.40\%} & \shortstack{30.417$\pm$3.969/39.521$\pm$8.185/42.528$\pm$9.226\\48.18$\pm$3.71\%} & \shortstack{35.019$\pm$2.895/51.095$\pm$10.587/52.968$\pm$11.777\\45.79$\pm$4.82\%} \\
Fixed 1024 & --- & \shortstack{46.166$\pm$2.695/56.066$\pm$8.926/60.010$\pm$8.249\\14.79$\pm$6.43\%} & \shortstack{64.513$\pm$5.256/81.064$\pm$7.696/85.365$\pm$6.680\\16.98$\pm$8.13\%} & \shortstack{69.132$\pm$7.398/84.538$\pm$6.287/87.014$\pm$6.103\\16.58$\pm$8.01\%} \\
Fixed 2048 & --- & \shortstack{14.962$\pm$2.848/28.495$\pm$2.941/31.296$\pm$2.442\\31.83$\pm$6.37\%} & \shortstack{37.568$\pm$6.087/46.906$\pm$4.101/48.642$\pm$4.369\\35.97$\pm$7.43\%} & \shortstack{40.107$\pm$5.584/56.469$\pm$5.730/58.163$\pm$5.731\\35.18$\pm$6.99\%} \\
Fixed 4096 & --- & \shortstack{\underline{1.193}$\pm$0.074/\underline{2.308}$\pm$0.320/\underline{3.403}$\pm$0.503\\82.50$\pm$5.97\%} & \shortstack{\underline{1.756}$\pm$0.051/\underline{3.656}$\pm$1.188/\underline{5.138}$\pm$1.172\\82.51$\pm$5.98\%} & \shortstack{\underline{2.886}$\pm$1.332/5.237$\pm$2.570/6.253$\pm$2.499\\82.49$\pm$5.97\%} \\
Fixed 8192 & --- & \shortstack{1.990$\pm$0.362/3.182$\pm$0.408/4.290$\pm$0.661\\86.44$\pm$0.31\%} & \shortstack{2.827$\pm$0.793/3.990$\pm$0.893/5.494$\pm$0.742\\86.50$\pm$0.26\%} & \shortstack{3.287$\pm$0.956/\underline{4.766}$\pm$1.177/\underline{5.868}$\pm$1.144\\86.46$\pm$0.31\%} \\
\bottomrule
\end{tabular}
}
\caption{Eviction-stress results for Figure~\ref{fig:table3-evict}: P50/P90/P99 TTFT (s) over hit rate (\%) (three-run mean $\pm$ std).}
\label{tab:main-workload-results}
\end{table}

\begin{table}[H]
\centering
\scriptsize
\setlength{\tabcolsep}{2.2pt}
\renewcommand{\arraystretch}{1.08}
\resizebox{\textwidth}{!}{%
\begin{tabular}{lcccc}
\toprule
\textbf{Configuration} & \shortstack{\textbf{0.5 RPS}\\\textbf{1.632 TPM}} & \shortstack{\textbf{1 RPS}\\\textbf{3.075 TPM}} & \shortstack{\textbf{2 RPS}\\\textbf{5.719 TPM}} & \shortstack{\textbf{3 RPS}\\\textbf{7.733 TPM}} \\
\midrule
\multicolumn{5}{l}{\textbf{Execution-chunk ablation (stride fixed at 4{,}096)}} \\
Fixed 1024 & \shortstack{0.484$\pm$0.002/1.904$\pm$0.010/4.694$\pm$0.432\\80.09$\pm$0.00\%} & \shortstack{0.717$\pm$0.002/2.308$\pm$0.004/3.530$\pm$0.005\\74.61$\pm$0.00\%} & \shortstack{1.668$\pm$0.004/3.234$\pm$0.011/6.420$\pm$0.005\\74.70$\pm$0.00\%} & \shortstack{4.424$\pm$0.019/7.038$\pm$0.007/11.477$\pm$0.026\\74.70$\pm$0.00\%} \\
Fixed 2048 & \shortstack{0.600$\pm$0.001/1.880$\pm$0.006/4.405$\pm$0.020\\80.55$\pm$0.02\%} & \shortstack{0.894$\pm$0.003/2.051$\pm$0.002/2.946$\pm$0.010\\75.06$\pm$0.02\%} & \shortstack{1.345$\pm$0.023/2.788$\pm$0.006/4.414$\pm$0.011\\75.11$\pm$0.02\%} & \shortstack{2.322$\pm$0.018/4.447$\pm$0.019/6.929$\pm$0.002\\75.12$\pm$0.02\%} \\
Fixed 4096 (coupled) & \shortstack{1.051$\pm$0.110/2.036$\pm$0.199/2.647$\pm$0.343\\80.13$\pm$0.05\%} & \shortstack{1.382$\pm$0.278/2.456$\pm$0.360/3.218$\pm$0.296\\75.55$\pm$1.49\%} & \shortstack{1.931$\pm$0.408/4.118$\pm$0.884/6.825$\pm$1.743\\75.56$\pm$1.48\%} & \shortstack{2.770$\pm$0.509/4.721$\pm$0.534/6.451$\pm$0.445\\75.56$\pm$1.48\%} \\
SGLang-Dyn, $s{=}4096$ & \shortstack{1.240$\pm$0.014/2.487$\pm$0.075/4.899$\pm$0.140\\77.39$\pm$0.15\%} & \shortstack{1.570$\pm$0.039/2.415$\pm$0.043/3.794$\pm$0.024\\75.84$\pm$0.14\%} & \shortstack{2.375$\pm$0.079/4.302$\pm$0.055/5.666$\pm$0.077\\76.07$\pm$0.19\%} & \shortstack{7.923$\pm$0.089/9.391$\pm$0.165/10.466$\pm$0.219\\76.07$\pm$0.19\%} \\
Dynamic chunk & \shortstack{0.495$\pm$0.004/1.773$\pm$0.018/2.174$\pm$0.030\\80.02$\pm$0.20\%} & \shortstack{0.752$\pm$0.030/2.094$\pm$0.036/2.928$\pm$0.045\\74.57$\pm$0.22\%} & \shortstack{1.477$\pm$0.045/3.087$\pm$0.024/4.998$\pm$0.107\\74.64$\pm$0.17\%} & \shortstack{2.716$\pm$0.164/5.403$\pm$0.054/7.254$\pm$0.088\\74.64$\pm$0.17\%} \\
Dynamic + selector (\ours{}) & \shortstack{0.493$\pm$0.003/1.710$\pm$0.132/2.138$\pm$0.059\\80.06$\pm$0.13\%} & \shortstack{0.724$\pm$0.015/2.017$\pm$0.091/2.813$\pm$0.027\\75.46$\pm$1.32\%} & \shortstack{1.355$\pm$0.029/2.854$\pm$0.144/4.598$\pm$0.162\\75.50$\pm$1.28\%} & \shortstack{2.453$\pm$0.010/5.068$\pm$0.130/6.618$\pm$0.459\\75.55$\pm$1.34\%} \\
\midrule
\multicolumn{5}{l}{\textbf{Stride ablation (execution chunk fixed; $s{=}4096$ rows above)}} \\
Fixed 1024 (coupled) & \shortstack{3.863$\pm$0.224/6.925$\pm$0.540/8.830$\pm$0.558\\12.42$\pm$2.66\%} & \shortstack{40.070$\pm$0.352/48.998$\pm$2.880/51.938$\pm$2.075\\12.20$\pm$2.78\%} & \shortstack{61.786$\pm$0.416/77.022$\pm$0.420/78.748$\pm$0.192\\12.20$\pm$2.78\%} & \shortstack{67.327$\pm$2.368/78.708$\pm$0.820/81.225$\pm$1.358\\11.87$\pm$2.22\%} \\
Fixed 1024, $s{=}8192$ & \shortstack{0.597$\pm$0.004/1.958$\pm$0.003/4.498$\pm$0.017\\75.90$\pm$0.00\%} & \shortstack{0.782$\pm$0.007/1.924$\pm$0.007/3.542$\pm$0.005\\74.42$\pm$0.00\%} & \shortstack{1.837$\pm$0.010/3.808$\pm$0.014/5.198$\pm$0.016\\74.67$\pm$0.00\%} & \shortstack{8.275$\pm$0.036/9.603$\pm$0.036/10.836$\pm$0.230\\75.42$\pm$0.00\%} \\
Fixed 2048 (coupled) & \shortstack{2.151$\pm$0.178/4.364$\pm$0.481/5.944$\pm$0.650\\31.86$\pm$3.40\%} & \shortstack{14.447$\pm$1.629/23.894$\pm$1.459/25.185$\pm$1.069\\30.99$\pm$2.22\%} & \shortstack{34.908$\pm$1.923/43.365$\pm$1.981/45.302$\pm$2.213\\33.58$\pm$2.21\%} & \shortstack{35.753$\pm$1.998/51.743$\pm$3.590/53.023$\pm$3.606\\34.01$\pm$2.96\%} \\
Fixed 2048, $s{=}8192$ & \shortstack{0.770$\pm$0.009/1.961$\pm$0.004/4.440$\pm$0.005\\76.37$\pm$0.02\%} & \shortstack{0.942$\pm$0.005/1.866$\pm$0.002/2.967$\pm$0.006\\75.46$\pm$0.20\%} & \shortstack{1.431$\pm$0.038/2.554$\pm$0.017/4.062$\pm$0.082\\76.31$\pm$0.46\%} & \shortstack{2.921$\pm$0.140/5.771$\pm$0.150/6.554$\pm$0.052\\76.40$\pm$0.53\%} \\
Fixed 4096, $s{=}8192$ & \shortstack{1.282$\pm$0.017/2.477$\pm$0.142/4.713$\pm$1.567\\77.45$\pm$0.02\%} & \shortstack{1.100$\pm$0.016/2.233$\pm$0.001/3.004$\pm$0.010\\80.00$\pm$0.00\%} & \shortstack{2.102$\pm$0.009/3.094$\pm$0.025/4.609$\pm$0.014\\77.47$\pm$0.01\%} & \shortstack{3.380$\pm$0.346/5.487$\pm$0.190/6.786$\pm$0.256\\77.47$\pm$0.01\%} \\
Dynamic chunk (coupled) & \shortstack{0.636$\pm$0.019/4.108$\pm$0.107/5.298$\pm$0.060\\62.65$\pm$1.45\%} & \shortstack{1.654$\pm$0.059/9.866$\pm$0.719/12.336$\pm$0.808\\58.64$\pm$0.82\%} & \shortstack{8.136$\pm$0.484/14.246$\pm$1.030/15.524$\pm$1.034\\61.66$\pm$0.85\%} & \shortstack{16.012$\pm$0.892/19.253$\pm$0.969/21.224$\pm$0.925\\61.66$\pm$0.86\%} \\
Dynamic chunk, $s{=}8192$ & \shortstack{0.562$\pm$0.002/1.838$\pm$0.001/2.133$\pm$0.004\\77.43$\pm$0.05\%} & \shortstack{0.764$\pm$0.009/1.937$\pm$0.023/2.893$\pm$0.061\\75.87$\pm$0.06\%} & \shortstack{1.388$\pm$0.069/2.913$\pm$0.023/4.899$\pm$0.081\\76.19$\pm$0.08\%} & \shortstack{3.247$\pm$0.065/6.156$\pm$0.067/7.096$\pm$0.087\\76.24$\pm$0.04\%} \\
Fixed 4096, selector on & \shortstack{1.128$\pm$0.006/2.173$\pm$0.038/2.865$\pm$0.001\\80.13$\pm$0.02\%} & \shortstack{1.560$\pm$0.010/2.720$\pm$0.011/3.698$\pm$0.057\\74.69$\pm$0.01\%} & \shortstack{2.188$\pm$0.030/5.928$\pm$1.299/16.074$\pm$13.360\\74.72$\pm$0.01\%} & \shortstack{3.179$\pm$0.043/5.274$\pm$0.060/7.107$\pm$0.012\\74.73$\pm$0.01\%} \\
\bottomrule
\end{tabular}
}
\caption{Chunk $\times$ stride ablation matrix on \texttt{hicache\_std}: P50/P90/P99 TTFT (s) over hit rate (\%) (three-run mean $\pm$ std).}
\label{tab:fast-controller-ablation}
\end{table}

\begin{table}[H]
\centering
\scriptsize
\setlength{\tabcolsep}{3.5pt}
\renewcommand{\arraystretch}{1.08}
\begin{tabular*}{\textwidth}{@{\extracolsep{\fill}}lcccc@{}}
\toprule
\multicolumn{5}{@{}l}{\textbf{(a) Fast execution controller OAT sensitivity on \texttt{std\_mixed} (TTFT in ms: P50/P90/P99, Hit\%)}} \\
\midrule
\textbf{Setting} & \textbf{1.0 RPS (P50/P90/P99)} & \textbf{Hit\%} & \textbf{3.0 RPS (P50/P90/P99)} & \textbf{Hit\%} \\
\midrule
Default ($\rho_{\max}{=}0.94$, $\delta_{\uparrow}{=}2\%$, $\delta_{\downarrow}{=}8\%$, $W_r{=}12$\,s) & 548.1/1688.5/2595.3 & 80.44\% & 1815.3/3671.4/5264.9 & 80.48\% \\
$\rho_{\max} = 0.90$ & 555.7/1732.0/2572.3 & 80.45\% & 1815.8/3733.0/5276.9 & 80.48\% \\
$\rho_{\max} = 0.97$ & 555.8/1765.6/2572.2 & 80.44\% & 1831.3/3659.6/5354.0 & 80.48\% \\
Upshift margin $\delta_{\uparrow} = 1\%$ & 556.7/1730.6/2569.2 & 80.44\% & 1815.4/3678.9/5277.3 & 80.48\% \\
Upshift margin $\delta_{\uparrow} = 4\%$ & 557.4/1728.0/2596.9 & 80.44\% & 1817.3/3684.7/5283.8 & 80.48\% \\
Downshift margin $\delta_{\downarrow} = 4\%$ & 556.2/1725.7/2571.0 & 80.44\% & 1827.4/3684.4/5285.0 & 80.48\% \\
Downshift margin $\delta_{\downarrow} = 12\%$ & 560.7/1760.3/2569.9 & 80.44\% & 1822.1/3688.3/5292.8 & 80.48\% \\
Arrival-rate window $W_r = 6$\,s & 577.4/1759.1/2571.1 & 80.44\% & 1923.4/3661.0/5162.9 & 80.48\% \\
Arrival-rate window $W_r = 24$\,s & 556.6/1725.5/2571.1 & 80.44\% & 1796.7/3543.9/4838.8 & 80.48\% \\
\bottomrule
\end{tabular*}

\vspace{4pt}
\begin{tabular*}{\textwidth}{@{\extracolsep{\fill}}lccc@{}}
\toprule
\multicolumn{4}{@{}l}{\textbf{(b) Slow persistence controller OAT sensitivity on \texttt{hicache\_std} (TTFT in s: P50/P99 (Hit\%))}} \\
\midrule
\textbf{Setting} & \textbf{0.5 RPS} & \textbf{1.0 RPS} & \textbf{3.0 RPS} \\
\midrule
Default ($\rho_{\mathrm{safe}}{=}0.90$, $\omega{=}0.15$, $g_{\min}{=}5\%$, $W_s{=}30$\,s, $K{=}2$, $T_{\mathrm{cd}}{=}60$\,s) & 0.491/2.170 (80.1\%) & 0.739/2.811 (74.7\%) & 2.477/6.949 (74.7\%) \\
Safety margin $\rho_{\mathrm{safe}} = 0.85$ & 0.490/2.182 (80.1\%) & 0.738/2.810 (74.7\%) & 2.431/6.878 (74.8\%) \\
Safety margin $\rho_{\mathrm{safe}} = 0.95$ & 0.492/2.176 (80.2\%) & 0.732/2.808 (74.7\%) & 2.422/6.870 (74.8\%) \\
Occupancy weight $\omega_{\mathrm{state}} = 0.05$ & 0.491/2.170 (80.1\%) & 0.730/2.813 (74.7\%) & 2.474/6.878 (74.8\%) \\
Occupancy weight $\omega_{\mathrm{state}} = 0.30$ & 0.488/2.174 (80.2\%) & 0.741/2.810 (74.7\%) & 2.439/6.965 (74.8\%) \\
Min. predicted gain $g_{\min} = 2\%$ & 0.495/2.125 (79.8\%) & 0.759/2.827 (74.3\%) & 2.524/7.093 (74.4\%) \\
Min. predicted gain $g_{\min} = 10\%$ & 0.490/2.179 (80.2\%) & 0.740/2.814 (74.7\%) & 2.401/6.870 (74.8\%) \\
Stride window $W_s = 15$\,s & 0.496/2.138 (79.8\%) & 0.766/2.820 (74.3\%) & 2.500/6.998 (74.5\%) \\
Stride window $W_s = 60$\,s & 0.491/2.120 (80.1\%) & 0.705/2.796 (77.2\%) & 2.496/6.248 (77.3\%) \\
Confirmations $K = 1$ & 0.491/2.177 (80.1\%) & 0.735/2.849 (74.7\%) & 2.452/6.903 (74.7\%) \\
Confirmations $K = 3$ & 0.496/2.173 (80.1\%) & 0.744/2.813 (74.7\%) & 2.432/6.656 (74.8\%) \\
Cooldown $T_{\mathrm{cd}} = 30$\,s & 0.492/2.175 (80.1\%) & 0.741/2.844 (74.7\%) & 2.471/6.831 (74.7\%) \\
Cooldown $T_{\mathrm{cd}} = 120$\,s & 0.494/2.175 (80.1\%) & 0.734/2.839 (74.7\%) & 2.459/6.903 (74.7\%) \\
\bottomrule
\end{tabular*}
\caption{OAT hyperparameter sensitivity results for Figure~\ref{fig:sensitivity-oat}.}
\label{tab:sensitivity-oat}
\end{table}

\subsection{Multi-Regime Capacity Crossing Over Four Strides}
\label{app:capcross-4stride}

Table~\ref{tab:capcross-4stride} reports the full numerical results for the
four-stride capacity-crossing ablation in Section~\ref{sec:ablation}.  All five
arms run on GLM-5.3-Flash with dynamic execution chunking ($c=\mathrm{Dyn}$)
and $\text{mem\_fraction\_static}=0.45$ (1,715 host Mamba state slots and
33.4M host KV tokens).  The workload steps causally without flushing caches
through 40, 80, 160, and 320 64k-token documents across four 90\,s phases that
issue 585, 450, 225, and 180 requests at 6.5, 5.0, 2.5, and 2.0\,RPS (1,440
requests in total, uniform prefix cut lengths in $[24{,}576, 57{,}344)$ at step
512).  Each phase keeps host KV occupancy $\le 61.3\%$ while matching one
stride's $0.75\times$ state-pool footprint (1,280 of 1,715 slots) and pushing
finer strides into $1.49\times$--$5.97\times$ oversubscription.  All 20
arm-phase runs finish with zero request errors and zero PP relay fallbacks.  In
Phase~D, \ours{} trails Fixed $s{=}16{,}384$ ($0.546$ vs.\ $0.533$\,s P50)
solely because causal non-flushing transitions leave earlier denser checkpoints
from Phases~A--C in the pool until evicted.

\begin{table}[H]
\centering
\scriptsize
\setlength{\tabcolsep}{2.5pt}
\renewcommand{\arraystretch}{1.08}
\resizebox{\textwidth}{!}{%
\begin{tabular}{lccccc}
\toprule
\textbf{Configuration} & \shortstack{\textbf{Phase A}\\\textbf{40 docs, 6.5 RPS}} & \shortstack{\textbf{Phase B}\\\textbf{80 docs, 5.0 RPS}} & \shortstack{\textbf{Phase C}\\\textbf{160 docs, 2.5 RPS}} & \shortstack{\textbf{Phase D}\\\textbf{320 docs, 2.0 RPS}} & \shortstack{\textbf{4-Phase Mean}\\\textbf{(1,440 reqs)}} \\
\midrule
\ours{} ($\mathcal{S}_4{=}\{2\text{k},4\text{k},8\text{k},16\text{k}\}$) & \shortstack{\underline{0.576}/\underline{0.686}/\underline{0.759}\\95.75\%} & \shortstack{\underline{0.553}/\textbf{0.647}/\textbf{0.723}\\\underline{95.76\%}} & \shortstack{\textbf{0.360}/\textbf{0.715}/\underline{1.058}\\\textbf{93.05\%}} & \shortstack{\underline{0.546}/\underline{1.141}/\underline{1.828}\\\underline{81.45\%}} & \shortstack{\textbf{0.509}/\textbf{0.797}/\textbf{1.092}\\\textbf{91.50\%}} \\
Fixed $s{=}2{,}048$ & \shortstack{0.578/0.688/0.765\\\underline{95.79\%}} & \shortstack{\textbf{0.551}/\underline{0.650}/0.724\\\textbf{95.90\%}} & \shortstack{0.382/1.212/1.984\\88.58\%} & \shortstack{14.078/24.786/25.759\\40.92\%} & \shortstack{3.897/6.834/7.308\\80.30\%} \\
Fixed $s{=}4{,}096$ & \shortstack{\textbf{0.569}/\textbf{0.667}/\textbf{0.729}\\\textbf{96.06\%}} & \shortstack{0.577/0.665/\underline{0.723}\\95.44\%} & \shortstack{\underline{0.370}/0.890/2.130\\90.37\%} & \shortstack{9.673/17.983/19.227\\45.51\%} & \shortstack{2.797/5.051/5.702\\81.85\%} \\
Fixed $s{=}8{,}192$ & \shortstack{0.668/0.878/1.074\\92.97\%} & \shortstack{0.647/0.835/0.961\\91.99\%} & \shortstack{0.397/\underline{0.760}/\textbf{0.821}\\\underline{91.20\%}} & \shortstack{0.914/2.132/2.800\\75.89\%} & \shortstack{\underline{0.656}/\underline{1.151}/\underline{1.414}\\\underline{88.01\%}} \\
Fixed $s{=}16{,}384$ & \shortstack{1.765/8.905/9.469\\89.79\%} & \shortstack{1.018/1.688/2.202\\87.72\%} & \shortstack{0.616/1.079/1.469\\85.16\%} & \shortstack{\textbf{0.533}/\textbf{1.135}/\textbf{1.314}\\\textbf{82.40\%}} & \shortstack{0.983/3.202/3.614\\86.27\%} \\
\bottomrule
\end{tabular}
}
\caption{Four-stride capacity-crossing results for Figure~\ref{fig:ablation-bars}: P50/P90/P99 TTFT (s) over hit rate (\%) (\textbf{best}, \underline{second-best}).}
\label{tab:capcross-4stride}
\end{table}

\subsection{Comparison and Orthogonality with Marconi Eviction}
\label{app:marconi-comparison}

Marconi's open-source artifact~\citep{pan2025marconi} is a CPU trace-driven
radix-tree simulator without GPU prefill execution, chunked pipeline
parallelism, or separated KV and recurrent-state pools.  To compare directly
under identical state-pool constraints, we evaluate Marconi's admission and
utility-aware eviction (\texttt{evict\_v2}) inside a calibrated hybrid
checkpoint simulator ($C_{\mathrm{state}}{=}1{,}715$ slots) on two traces:
(a)~the four-phase \texttt{capcross4\_v1} trace (720 requests at constant
2.0\,RPS), the constant-rate variant of the 1,440-request
\texttt{capcross4\_varrps\_v1} trace in Table~\ref{tab:capcross-4stride},
where simulated \ours{}~(V4)~+~LRU matches the hardware hit rate closely
(88.00\% vs.\ 89.59\% on GLM-5.3-Flash),
and (b)~a skewed Zipf ($s{=}1.0$, 320 64k-token documents, 720 requests) trace
testing hot/cold document popularity skew.  We evaluate three Marconi variants:
\texttt{Marconi-Orig} (leaf and branch-off checkpointing only),
\texttt{Marconi-OrigMem} (periodic strides with \texttt{evict\_v2} using its
original combined KV+SSM byte denominator, reporting the best efficiency weight
$\alpha^* \in \{0, 0.5, 1, 2, 5, 20\}$), and \texttt{Marconi-Slot} (a stronger
adaptation for separated pools that normalizes FLOP savings by unit slot cost).

Table~\ref{tab:marconi-comparison} highlights three findings.  First,
\texttt{Marconi-Orig} achieves only 49.12\% mean hit rate on
\texttt{capcross4\_v1} and 59.18\% on Zipf because branch-only placement
cannot serve arbitrary partial-prefix cuts without periodic checkpoints.
Second, grafting \texttt{evict\_v2} onto fixed fine strides does not remove
the cost of over-dense checkpointing: \texttt{Marconi-OrigMem} still drops to
38.83\%--55.58\% in Phase~D (trailing \ours{}~+~LRU at 73.76\%/88.00\% mean),
while even the strongest oracle-tuned \texttt{Marconi-Slot} ($\alpha^*{=}20$)
incurs $1.72$--$3.63\times$ more checkpoint writes (4,997--10,566 vs.\ 2,912)
and $2.74$--$7.39\times$ more evictions (3,282--8,851 vs.\ 1,197) on
\texttt{capcross4\_v1}---and $2.0$--$4.2\times$ more writes on Zipf---by
continually writing fine checkpoints and thinning intermediate nodes via
eviction.  Third, our source-rate stride controller and Marconi's eviction are
complementary: pairing \ours{}~(V4) with \texttt{Marconi-Slot} at default
$\alpha{=}1.0$ achieves 92.05\% mean hit rate on \texttt{capcross4\_v1} and the
highest Zipf hit rate overall (90.45\%) while keeping checkpoint writes and
evictions at the minimum (2,620--2,845 writes and 905--1,130 evictions).

\begin{table}[H]
\centering
\scriptsize
\setlength{\tabcolsep}{3.5pt}
\renewcommand{\arraystretch}{1.05}
\resizebox{\textwidth}{!}{%
\begin{tabular}{lrrrrrrr}
\toprule
\multicolumn{8}{l}{\textbf{(a) Four-phase capacity crossing (\texttt{capcross4\_v1}, 1,715 state slots, 720 reqs)}} \\
\midrule
\textbf{Policy} & \textbf{Phase A} & \textbf{Phase B} & \textbf{Phase C} & \textbf{Phase D} & \textbf{Mean Hit\%} & \textbf{Writes} & \textbf{Evictions} \\
\midrule
Fixed $s{=}2{,}048$ + LRU & \textbf{97.96\%} & 77.54\% & 41.30\% & 23.03\% & 59.96\% & 15,221 & 13,506 \\
Fixed $s{=}4{,}096$ + LRU & 95.38\% & 95.38\% & 73.30\% & 40.32\% & 76.10\% & 6,145 & 4,430 \\
Marconi-Orig (branch-only, $\alpha{=}1$) & 53.38\% & 57.96\% & 49.68\% & 35.47\% & 49.12\% & 1,012 & 0 \\
Fixed $s{=}2{,}048$ + Marconi-OrigMem ($\alpha^*{=}0.5$) & \textbf{97.96\%} & 90.76\% & 69.86\% & 38.83\% & 74.35\% & 13,213 & 11,498 \\
Fixed $s{=}4{,}096$ + Marconi-OrigMem ($\alpha^*{=}2.0$) & 95.38\% & 95.38\% & 90.39\% & 55.58\% & 84.18\% & 5,581 & 3,866 \\
Fixed $s{=}2{,}048$ + Marconi-Slot ($\alpha^*{=}20$) & \textbf{97.96\%} & \textbf{96.38\%} & \underline{93.29\%} & \underline{85.69\%} & \textbf{93.33\%} & 10,566 & 8,851 \\
Fixed $s{=}4{,}096$ + Marconi-Slot ($\alpha^*{=}20$) & 95.38\% & 95.38\% & \textbf{93.49\%} & \textbf{85.97\%} & \underline{92.56\%} & 4,997 & 3,282 \\
\ours{} (V4) + LRU & 95.38\% & \underline{95.72\%} & 87.12\% & 73.76\% & 88.00\% & \underline{2,912} & \underline{1,197} \\
\ours{} (V4) + Marconi-Slot ($\alpha{=}1.0$) & 95.38\% & \underline{95.72\%} & 92.00\% & 85.11\% & 92.05\% & \textbf{2,845} & \textbf{1,130} \\
\midrule
\multicolumn{8}{l}{\textbf{(b) Skewed Zipf workload ($s{=}1.0$, 320 docs, 1,715 state slots, 720 reqs)}} \\
\midrule
\textbf{Policy} & \multicolumn{2}{r}{\textbf{Hit\%}} & \multicolumn{2}{r}{\textbf{Uncached}} & \textbf{Writes} & \textbf{Evictions} & \\
\midrule
Fixed $s{=}2{,}048$ + LRU & \multicolumn{2}{r}{60.28\%} & \multicolumn{2}{r}{11.65M} & 15,331 & 13,616 & \\
Fixed $s{=}4{,}096$ + LRU & \multicolumn{2}{r}{69.47\%} & \multicolumn{2}{r}{8.95M} & 6,669 & 4,954 & \\
Marconi-Orig (branch-only, $\alpha{=}1$) & \multicolumn{2}{r}{59.18\%} & \multicolumn{2}{r}{11.97M} & 926 & 0 & \\
Fixed $s{=}2{,}048$ + Marconi-Slot ($\alpha{=}1.0$) & \multicolumn{2}{r}{\underline{88.66\%}} & \multicolumn{2}{r}{\underline{3.33M}} & 11,268 & 9,553 & \\
Fixed $s{=}4{,}096$ + Marconi-Slot ($\alpha{=}1.0$) & \multicolumn{2}{r}{87.78\%} & \multicolumn{2}{r}{3.58M} & 5,358 & 3,643 & \\
\ours{} (V4) + LRU & \multicolumn{2}{r}{73.70\%} & \multicolumn{2}{r}{7.71M} & \underline{2,706} & \underline{991} & \\
\ours{} (V4) + Marconi-Slot ($\alpha{=}1.0$) & \multicolumn{2}{r}{\textbf{90.45\%}} & \multicolumn{2}{r}{\textbf{2.80M}} & \textbf{2,620} & \textbf{905} & \\
\bottomrule
\end{tabular}
}
\caption{Trace-driven comparison with Marconi~\citep{pan2025marconi} (\textbf{best}, \underline{second-best} hit rate and periodic-checkpointing churn).}
\label{tab:marconi-comparison}
\end{table}

\end{document}